\documentclass[conference]{IEEEtran}
\IEEEoverridecommandlockouts

\usepackage{amsmath}
\usepackage{amssymb}
\usepackage{graphicx}
\usepackage{booktabs}
\usepackage{xcolor}
\usepackage{tikz}
\usepackage{pgfplots}
\pgfplotsset{compat=1.18}
\usetikzlibrary{arrows.meta,positioning,shapes.geometric,shapes.symbols,fit,backgrounds,calc}
\usepackage{algorithm}
\usepackage{algpseudocode}
\usepackage{cite}
\usepackage{url}
\usepackage{placeins}
\usepackage[hidelinks]{hyperref}
\definecolor{rulePD}{HTML}{257DE0}
\definecolor{ruleRRSI}{HTML}{F47230}
\definecolor{ruleCI}{HTML}{00B894}
\definecolor{ruleNaive}{HTML}{F2A600}

\newcommand{\Rjury}{R_{\mathrm{jury}}}
\newcommand{\Pstage}{P_{\mathrm{stage}}}
\newcommand{\Pctrl}{P_{\mathrm{ctrl}}}
\newcommand{\twoline}[2]{\shortstack[c]{#1\\#2}}
\newcommand{\method}{Onus}

\newcommand{\FSCandidates}{262}
\newcommand{\FSIncluded}{126}
\newcommand{\FSExcluded}{136}
\newcommand{\FSRaw}{33}
\newcommand{\FSReportedOnly}{93}
\newcommand{\FSChanges}{78}
\newcommand{\FSVerdGain}{48}
\newcommand{\FSLastGain}{35}
\newcommand{\FSVerdNoChange}{23}
\newcommand{\FSLastNoChange}{20}
\newcommand{\FSVerdNotProven}{21}
\newcommand{\FSLastNotProven}{8}
\newcommand{\FSVerdFailed}{31}
\newcommand{\FSLastFailed}{15}
\newcommand{\FSVerdUnclassified}{3}
\newcommand{\FSRoles}{12}
\newcommand{\FSGainQloAll}{$+17$}
\newcommand{\FSGainMedAll}{$+27$}
\newcommand{\FSGainQhiAll}{$+49$}
\newcommand{\FSGainQloRaw}{$+25$}
\newcommand{\FSGainMedRaw}{$+50$}
\newcommand{\FSGainQhiRaw}{$+67$}
\newcommand{\FSRetestN}{12}
\newcommand{\FSRetestConfirmed}{1}
\newcommand{\FSRetestUnconfirmed}{11}
\newcommand{\FSRawLtSixPairs}{7}
\newcommand{\FSRawNoGainCase}{3}
\newcommand{\FSRawLeTwoFinding}{27}
\newcommand{\FSMedianCases}{3}
\newcommand{\FSMedianReps}{3}
\newcommand{\FSRepsLeThree}{96}
\newcommand{\FSLanded}{70}
\newcommand{\FSParked}{7}
\newcommand{\FSOpen}{1}
\newcommand{\FSPreregBefore}{11}
\newcommand{\FSPreregAfter}{1}
\newcommand{\FSPreregUnknown}{114}
\newcommand{\FSPreregUnknownReported}{93}
\newcommand{\FSPreregUnknownRaw}{21}
\newcommand{\FSPreregAbsent}{3}
\newcommand{\FSCtlWith}{111}
\newcommand{\FSCtlWithout}{15}
\newcommand{\FSCtlMoved}{23}
\newcommand{\FSCtlMovedFailed}{18}
\newcommand{\FSCtlMovedNotProven}{3}
\newcommand{\FSCtlMovedNoChange}{1}
\newcommand{\FSCtlMovedGain}{1}
\newcommand{\FSCtlMovedLanded}{19}
\newcommand{\FSNullComparisons}{49}
\newcommand{\FSNullExperiments}{22}
\newcommand{\FSNullDown}{4}
\newcommand{\FSNullUp}{7}
\newcommand{\FSNullDownRate}{8\%}
\newcommand{\FSNullDownRateLo}{3\%}
\newcommand{\FSNullDownRateHi}{19\%}
\newcommand{\FSNullProven}{0}
\newcommand{\FSNullThreshold}{20}
\newcommand{\FSAmendTotal}{197}
\newcommand{\FSAmendExperiments}{100}
\newcommand{\FSJudgeScored}{95}
\newcommand{\FSJudgeOnly}{57}
\newcommand{\FSJudgePlusDet}{38}
\newcommand{\FSDetOnly}{31}
\newcommand{\FSJudgeCalibrated}{7}
\newcommand{\FSJudgeUncalibrated}{25}
\newcommand{\FSJudgeNotStated}{55}
\newcommand{\FSJudgeCalNotNeeded}{8}
\newcommand{\FSJudgeNoStatedCal}{88}
\newcommand{\FSCompared}{19}
\newcommand{\FSAgree}{18}
\newcommand{\FSAgreeTolerance}{2}
\newcommand{\FSDisagreeMaxGap}{3}
\newcommand{\FSInsampleYes}{51}
\newcommand{\FSInsampleNo}{61}
\newcommand{\FSInsampleUnknown}{14}
\newcommand{\FSCheckerBugExperiments}{38}
\newcommand{\FSCheckerBugs}{50}
\newcommand{\FSHarnessFlagsControl}{1}
\newcommand{\FSMultiRound}{34}
\newcommand{\FSMaxRounds}{5}
\newcommand{\FSVoidReported}{69}
\newcommand{\FSVoidDeclared}{3}
\newcommand{\FSRanLocal}{79}
\newcommand{\FSRanCloud}{25}
\newcommand{\FSRanUnknown}{22}
\newcommand{\FSTwoInputForms}{6}
\newcommand{\VerSample}{34}
\newcommand{\VerThreshold}{10\%}
\newcommand{\VerUnclassifiedBefore}{11}
\newcommand{\VerUnclassifiedResolved}{8}
\newcommand{\VerUnclassifiedLeft}{3}
\newcommand{\VerFields}{5}
\newcommand{\VerReextractedNames}{the amendment count, the judge calibration and the in-sample flag}
\newcommand{\VerVerdictClassErrors}{2}
\newcommand{\VerAcceptRuleErrors}{0}
\newcommand{\VerVerdictResidualOneIn}{17}
\newcommand{\FSSuites}{6}
\newcommand{\FSSuitesProvenFinding}{1}
\newcommand{\FSSuitesProvenChange}{0}
\newcommand{\FSSuitesNotProvenFinding}{5}
\newcommand{\FSSuitesProvenControl}{1}
\newcommand{\FSSuitesProvenControlDetail}{layout ($+11$ points, 95\% CI [$+0.4$, $+25.9$], $p=0.005$)}
\newcommand{\FSSuitesProvenPreexisting}{0}
\newcommand{\FSSuitesWithoutPreexisting}{3}
\newcommand{\FSPreexistingCases}{18}
\newcommand{\FSSuiteCtlDown}{1}
\newcommand{\FSSuiteCtlTotal}{27}
\newcommand{\FSHeldoutRuns}{1{,}180}
\newcommand{\FSHeldoutReps}{5}
\newcommand{\FWExperiments}{30}
\newcommand{\FWSims}{400}
\newcommand{\FWBoot}{1{,}000}
\newcommand{\FWSplitComparisons}{3{,}000}
\newcommand{\FWSplitPerExperiment}{100}
\newcommand{\FWSplitNaive}{30\%}
\newcommand{\FWSplitCIOnly}{12\%}
\newcommand{\FWSplitPD}{0.20\%}
\newcommand{\FWSplitPDLo}{0.09\%}
\newcommand{\FWSplitPDHi}{0.44\%}
\newcommand{\FWSplitRRSI}{0.20\%}
\newcommand{\FWRRSINull}{2{,}000}
\newcommand{\FWRRSIDeltaZero}{9}
\newcommand{\FWRRSIDeltaMed}{16}
\newcommand{\FWRRSIDeltaLo}{0}
\newcommand{\FWRRSIDeltaHi}{34}
\newcommand{\FWKList}{1, 4 and 8}
\newcommand{\FWNaiveKOne}{30\%}
\newcommand{\FWCIOnlyKOne}{1.7\%}
\newcommand{\FWPDKOne}{0.07\%}
\newcommand{\FWRRSIKOne}{0.01\%}
\newcommand{\FWNaiveKFour}{51\%}
\newcommand{\FWCIOnlyKFour}{4.5\%}
\newcommand{\FWPDKFour}{0.45\%}
\newcommand{\FWRRSIKFour}{0.04\%}
\newcommand{\FWNaiveKEight}{58\%}
\newcommand{\FWCIOnlyKEight}{6.7\%}
\newcommand{\FWPDKEight}{0.81\%}
\newcommand{\FWRRSIKEight}{0.07\%}
\newcommand{\FWPowerN}{12}
\newcommand{\FWPowerNaive}{12}
\newcommand{\FWPowerCICtl}{8}
\newcommand{\FWPowerPD}{1}
\newcommand{\FWRRSIPower}{8}
\newcommand{\FWPowerLtSix}{9}
\newcommand{\FSRulePassCount}{26}
\newcommand{\FSRuleCI}{22}
\newcommand{\FSRulePointDelta}{21}
\newcommand{\FSRuleCtl}{89}
\newcommand{\FSModelRecorded}{32}
\newcommand{\FSModelNotRecorded}{94}
\newcommand{\FSModelOpusMedium}{32}
\newcommand{\OLProvenFindingMin}{$+34$}
\newcommand{\OLProvenFindingDetail}{layout ($+34$ points, 95\% CI [$+11$, $+63$])}
\newcommand{\OLCIOnlyDetail}{general assistant ($+50$ points, 95\% CI [$+16$, $+77$]) and packaging ($+28$ points, 95\% CI [$+11$, $+46$])}
\newcommand{\OLCIOnlyPairs}{3 and 4}
\newcommand{\OLCIOnlyP}{$0.125$ and $0.0625$}
\newcommand{\OLRoleLayout}{29}
\newcommand{\OLRoleCircuit}{23}
\newcommand{\OLRoleRTL}{5}
\newcommand{\OLExDelta}{$+87.5$}
\newcommand{\OLExCI}{[$+50$, $+100$]}
\newcommand{\OLExP}{0.008}
\newcommand{\OLExReps}{4}
\newcommand{\OLExPairs}{8}
\newcommand{\OLExCaseOneBase}{0/4}
\newcommand{\OLExCtlOneBase}{4/4}
\newcommand{\OLExCaseTwoBase}{0/4}
\newcommand{\OLExCtlTwoBase}{4/4}
\newcommand{\OLExRoneCtlBase}{4/4}
\newcommand{\OLExRoneCtlChg}{0/4}
\newcommand{\OLExOwnMargin}{two}
\newcommand{\OLExOwnBase}{0/8}
\newcommand{\OLExOwnChg}{7/8}
\newcommand{\FSGainEffN}{42}
\newcommand{\FSReextractedIncluded}{115}
\newcommand{\FSNotReextracted}{11}
\newcommand{\FSNotReextractedChanges}{8}
\newcommand{\FSSuitesProvenChangeWord}{none}
\newcommand{\OLChgSuiteChanges}{six}
\newcommand{\OLChgN}{five}
\newcommand{\OLChgMean}{$+22.8$}
\newcommand{\OLChgCI}{[$+4.8$, $+45.7$]}
\newcommand{\OLChgP}{0.0625}
\newcommand{\OLChgMinP}{0.031}
\newcommand{\OLCircuitDrop}{13}
\newcommand{\OLCircuitCI}{[$-34$, $+0$]}
\newcommand{\OLCircuitPLoss}{0.047}
\newcommand{\OLSuitesNotProvenWithCases}{four}
\newcommand{\OLCtlLoLayout}{$+0.4$}
\newcommand{\OLCtlLoPackaging}{$+0.4$}
\newcommand{\OLCtlPhysCI}{[$-100$, $+0$]}
\newcommand{\OLCtlPhysDiffering}{one}
\newcommand{\OLCtlPhysPairs}{two}
\newcommand{\FSCtlMovedLandedLater}{10}
\newcommand{\OLExRoneFinding}{3}
\newcommand{\OLExRoneDelta}{$+91.7$}
\newcommand{\OLExRoneCI}{[$+67$, $+100$]}
\newcommand{\OLExRoneP}{0.0005}

\begin{document}

\title{Onus: Guilty Until Proven Better — Self-Improving Tool-Using Agents Without Verifiers}

\author{\IEEEauthorblockN{Yousef A. Radwan\textsuperscript{1}, Ahmad Yehia\textsuperscript{2}, Aly O. Abdelkareem\textsuperscript{3}, Abdelrahman Mohamed\textsuperscript{3},}
\IEEEauthorblockN{Hesham Omran\textsuperscript{3}, Mohamed Elhoseiny\textsuperscript{1}, Abduallah Mohamed\textsuperscript{3}}
\IEEEauthorblockA{\textsuperscript{1}King Abdullah University of Science and Technology \qquad \textsuperscript{2}The University of Texas at Austin \qquad \textsuperscript{3}AIDAChip}
\IEEEauthorblockA{Correspondence: \texttt{yousef.radwan@kaust.edu.sa} and \texttt{abdu@aidachip.com}}}

\maketitle

\begin{abstract}
Tool-using LLM agents now do open-ended expert work that no trusted verifier can score, and teams using frontier models through an API cannot change the weights; they can change only the agent's package: its prompts, skills, tool grants, approval gates and code. Most self-improving agents keep a package change that scores best on a benchmark or that an LLM judge prefers, so they can keep changes that only look better: a lucky run, or an answer the judge happens to like. We propose \method{}, a training-free method that treats every change as guilty until proven better. LLM judges from different vendors read the agent's runs and propose changes from failures that at least two of them agree on, but their findings never decide what is kept: a change stays only if its test flips from fail to pass and a pre-registered paired evaluation shows a statistically supported gain on the cases it targets while negative controls still pass. We study \method{} on \FSIncluded{} paired evaluations of changes to the agents of an industrial chip-design platform, run while the method was being developed. On their recorded runs, keeping the best-scoring candidate accepts pure noise in \FWNaiveKOne{} of single-candidate comparisons (\FWNaiveKEight{} for the best of eight); \method{} accepts it in \FWPDKOne{} (\FWPDKEight{}). Re-analysed under \method{}'s rule, the layout changes show a statistically supported gain of \OLProvenFindingMin{} points on the cases they target, and no suite shows a supported loss on controls. The rule confirms \FWPowerPD{} of the \FWPowerN{} reported gains with raw data: \FWPowerLtSix{} of them rest on fewer than six differing pairs, too few for an exact paired test at any effect size, which gives a concrete design rule for agent evaluations. We make no held-out claim.

\noindent Code: \url{https://github.com/AIDAChip-Inc/Onus}
\end{abstract}


\section{Introduction}

LLM agents have moved from answering questions to doing jobs: an agent reads a project, plans, calls tools that run for minutes or hours, reads their output and decides what to do next. In expert domains it hands work to people and to other agents, and it must know which decisions are its own and which belong to the person it works for. We call such a system a \emph{tool-using agent} and the domain expert who directs it its \emph{expert}.

Much of what such an agent produces has no single correct answer: a turn may propose a plan, explain why a tool run failed, or stop to ask for approval. An expert can tell a good turn from a bad one; no available program checks such turns completely and reliably. A unit test can confirm that a tool was called, but not that calling it was the right decision, that the explanation was honest about the evidence, or that the question was one only the expert could answer. Quality here is \emph{judged}, not \emph{computed}.

Two standard routes to improvement do not fit. Reinforcement learning with verifiable rewards (RLVR) has driven gains in mathematics and code~\cite{lambert2024tulu,guo2025deepseekr1}, but it needs a checker for each rollout. Noisy-verifier work~\cite{cai2025noisy} relaxes how accurate the checker must be, but still needs one. Training on a learned or noisy reward, as in RLAIF~\cite{lee2023rlaif} or RLNVR~\cite{krishnan2025rlnvr}, needs access to the weights. We assume \emph{frozen-model access}: the team calls the model through an API. The team \emph{can} change everything around the model: the system prompt, skills, tool grants, the rules that decide when the agent must stop for approval, and the platform code that runs tools and shapes their output. We call this the \emph{agent package} and treat it as the policy's parameters.

Training-free optimizers already improve frozen models by editing prompts~\cite{pryzant2023protegi,yang2023opro,agrawal2025gepa}, textual ``gradients'' over a computation graph~\cite{yuksekgonul2025textgrad}, or experiential context~\cite{cai2025tfgrpo}, and recent \emph{harness evolution} work edits the code, tools and memory around a frozen model~\cite{lee2026metaharness,zhang2026selfharness,park2026autosaddler,xia2026rrsi}. Four properties of our setting fall outside what these papers evaluate. First, a bad turn's root cause is often in the product's own code (a gate rule is too broad; the platform truncates a tool's output), not in a harness built around a benchmark. Second, each rollout drives real tools for minutes to hours and is often scored by a judge with error rates to measure, so candidates are costly to compare. Third, an update to an agent people rely on must be a reviewable change, pinned by a test, that does not break what was right. Fourth, people must be able to oversee the loop without being a step in it. We take a \emph{human-on-the-loop} position: the loop runs autonomously by default and no step waits for a person; a domain expert may steer when they choose (approve or veto a finding, label calibration runs, veto a change). Oversight is optional, a design property of the method, not an autonomy objective we optimize or measure.

Harness evolution already improves the whole harness of a frozen model~\cite{lee2026metaharness,zhang2026selfharness,park2026autosaddler,guo2026drevo,yang2026one}, some of it without a ground-truth verifier~\cite{nie2026tthe,xu2026harness2}, and some of it guards acceptance against noise or regressions: RRSI~\cite{xia2026rrsi} sets its acceptance floor from the spread of repeated runs of the base harness, and Self-Harness~\cite{zhang2026selfharness} rejects a candidate that degrades a held-out split. Concurrent work also gates acceptance statistically: by an exact paired test on discordant items~\cite{wang2026sage}, by anytime-valid betting tests on paired items, per decision~\cite{shawn2026pace} or with an error budget spent across rounds~\cite{gao2026trust}, or by a tolerance against an anchor~\cite{hamm2026tame}. As we read them, these score candidates on benchmark items with a verifier or reference answers, and none stages fail-first cases from a finding or registers each change before its run. To our knowledge, no published method combines three properties: (i)~a reward that no available program verifies serves only to propose changes; (ii)~a change is accepted only by a paired evaluation on fail-first cases staged from the finding and registered before the run, decided by a confidence bound and a permutation test, with matched negative controls; and (iii)~the method is evaluated retrospectively on paired experiments from a production platform, together with a measured false-win rate of its paired-evaluation acceptance step. Property (i) is a procedural separation, not a guarantee of correctness; we discuss shared judge errors and measure false wins under resampling.

\method{} splits the reward's job in two (Fig.~\ref{fig:loop}). \emph{The non-verifiable reward proposes}: a jury of judges from different model vendors (three in our instantiation) reads the agent's runs, and each change it proposes is a general change to the package, made from a failure that at least two judges agree on and paired with a test that fails without it. \emph{Verifiable evidence and pre-registered measurement dispose}: a change is kept only if its test flips, continuous integration is green, on the platform a multi-vendor review jury approves the code change, and a pre-registered \emph{paired evaluation} shows a gain on cases the loop stages from the finding while every negative control holds. A paired evaluation runs the base and the changed package on the same cases and repetitions and compares them case by case, offline, with no users exposed. The method does not hand-design its cases: each is mined read-only from the team's internal use of the platform or synthesised from the finding or a known gap, and is kept only if the current package fails it; pre-registration fixes the cases, the negative controls, the repetitions, the primary score, the acceptance criteria and the cost cap before the paired run.

We evaluate the method on the paired evaluations an industrial team ran on its chip design agents while the method was being developed, with the experiments that kept per-run data re-analysed under one rule. The evaluation supports claims about in-sample gains, controls and false wins.

\textbf{Contributions.}
\begin{enumerate}
\item \emph{A formulation of training-free policy improvement over agent packages} (Sec.~\ref{sec:formulation}): policy, episode, action, reward, update and acceptance each map to a logged artifact, with explicit limits of the RL analogy.
\item \emph{Split acceptance: the reward proposes, measurement disposes} (Sec.~\ref{sec:method}), as implemented here: a jury of $N\ge 3$ judges from different vendors, calibrated on held-aside graded runs or expert labels, whose findings need at least two calibrated judges, fail-first staged cases, a failing-then-passing test, a paired evaluation decided by a bootstrap bound and a permutation test, and matched negative controls. A/A and sham-harm checks of the dispose step are in the implementation but not in the \FSIncluded{}-experiment evaluation.
\item \emph{An evaluation on \FSIncluded{} paired evaluations} of \FSChanges{} package changes to the agents of a chip design platform (Secs.~\ref{sec:design}--\ref{sec:results}): a proven gain on finding cases in \FSSuitesProvenFinding{} of \FSSuites{} suites (layout) and in \FSSuitesProvenChangeWord{} when each change is the unit, no proven loss on controls, and an account of how closely the experiments followed the protocol (registration timing, amendments, repeated rounds, and judge calibration, stated for \FSJudgeCalibrated{} of \FSJudgeScored{} jury-scored experiments). The evaluation also includes a \emph{false-win resampling study} of the recorded runs at these sample sizes (Sec.~\ref{sec:results-falsewin}), which measures how often noise is kept by a naive keep-the-best rule, by an interval alone, by an adaptation of RRSI's noise-tolerance rule and by the \method{} rule, and how many reported gains each retains (the interval rule with controls added).
\end{enumerate}

\section{Related Work}\label{sec:related}

\textbf{RL from verifiable and non-verifiable rewards.} RLHF and RLAIF optimize weights against learned or AI-written preferences~\cite{christiano2017deep,ouyang2022instructgpt,lee2023rlaif,bai2022constitutional}; RLVR uses programmatic checkers~\cite{lambert2024tulu,shao2024deepseekmath,guo2025deepseekr1}, and noisy-verifier work corrects for known error rates~\cite{cai2025noisy}. Rubrics as Rewards~\cite{gunjal2025rubrics} and RLNVR~\cite{krishnan2025rlnvr} learn from judged or unverified signals. Two lessons carry over with conditions: a noisy reward can still drive improvement, but the noisy-verifier results cover random noise with modelled rates, not systematic misspecification; and a verifier is trustworthy only on what it checks. Three assumptions do not carry over: these methods update weights, assume many cheap rollouts, and use the reward that drives an update to justify keeping that update. \method{} separates these roles. Read as black-box search, it is closer to policy iteration: each round collects fresh rollouts from the current policy and each proposal targets the states where it failed.

\textbf{Training-free optimization and self-evolving agents.} Prompt optimizers~\cite{yang2023opro,pryzant2023protegi,khattab2024dspy,agrawal2025gepa}, TextGrad~\cite{yuksekgonul2025textgrad}, Trace (which also optimizes code)~\cite{cheng2024trace}, Training-Free GRPO~\cite{cai2025tfgrpo}, ACE~\cite{zhang2025ace} and Reflexion~\cite{shinn2023reflexion} edit text, code or memory with weights frozen (DSPy can also fine-tune). Self-modifying and code-evolving agents~\cite{hu2025adas,robeyns2025sica,zhang2025dgm,novikov2025alphaevolve} establish code as a medium for improvement~\cite{ren2026survey}. These systems choose among candidates by a benchmark or verifiable score, or by whether the feedback that proposed a candidate prefers it.

\textbf{Harness evolution.} Recent work optimizes the harness around a frozen model: instructions, tools, memory and control code. Meta-Harness~\cite{lee2026metaharness} lets a coding agent read earlier candidates' code, scores and traces, archives every candidate passing interface validation and selects on search-set results alone (score, or a Pareto frontier of score and context cost), with no noise estimate; MILO~\cite{jana2026milo} evolves harnesses with orchestrated agents. Acceptance rules differ. AutoSaddler~\cite{park2026autosaddler} keeps a patch that beats the incumbent on a mini-batch and selects the best on a development set; DREvo~\cite{guo2026drevo} returns the best of its candidates; Self-Harness~\cite{zhang2026selfharness} keeps an edit only if its pass count, summed over two attempts, rises on one of a held-in and a held-out split and falls on neither, with no statistical test; One Recipe, Many Harnesses~\cite{yang2026one} penalizes the share of previously solved instances an edit breaks and has each edit predict which instances it will fix or break; and RRSI~\cite{xia2026rrsi} treats a score change as a gain only when its aggregate evolve-set score exceeds the incumbent's by more than a noise tolerance (the spread of repeated evaluations of the unchanged base harness), admits smaller changes by a weighted trade-off of score, cost and structural novelty, caps token-cost growth per unit of gain, screens edits for leakage and limits how many edits a candidate bundles; its gate compares aggregate scores, with no per-task pairing, significance test or regression set. TTHE~\cite{nie2026tthe} evolves harness programs at test time from label-free execution signals, and Harness$^2$~\cite{xu2026harness2} composes edits from contrasts with a reference run, without a ground-truth verifier. A theoretical treatment~\cite{wei2026selfevolving} admits a revision only by a high-probability rule on fresh validation data and bounds retention under a regression budget. None of these updates weights; those that report experiments use public benchmarks, and none, as we read them, accepts by a pre-registered paired test with matched negative controls. Two studies question how such gains are measured. Wang et al.~\cite{wang2026rethinking} find that, on a terminal benchmark, an evolved harness did not beat matched-budget test-time scaling and, on a held-out split, gained no significant ground over its starting point (gains were larger on long-horizon games), and ask for matched baselines and held-out selection; Lin et al.~\cite{lin2026harness} show that writing a useful harness update and benefiting from it are separate abilities, so an update is not evidence of benefit. We agree. Our false-win resampling study (Sec.~\ref{sec:results-falsewin}) asks the related question of the acceptance rule itself: at real experiments' sample sizes, how often keeping the best-scoring candidate keeps noise.

\textbf{Keeping the proposer away from the decision.} Several recent systems separate the model that suggests a change from the rule that keeps it. In JURY-RL~\cite{chen2026juryrl}, majority votes propose an answer and a Lean proof decides whether it earns reward. PROCTOR~\cite{wahi2026oracle} treats an LLM judge as advisory and gates every prompt change on deterministic checks. AgentDevel~\cite{zhang2026agentdevel} promotes a new agent release by its fail-to-pass and pass-to-fail flips, Proof-or-Stop~\cite{huang2026proofstop} lets a coding agent advance only on fresh evidence, and a pre-registered ablation of an LLM security agent~\cite{moutesidis2026proposes} finds that a model verifier, not deterministic acceptance rules alone, changes what the agent reports. \method{} shares this separation. What it adds is the decision itself: a statistical test on paired runs, registered per change, on fail-first cases with matched negative controls, and a measurement of how often that test keeps noise. Concurrent acceptance gates also test paired items exactly~\cite{wang2026sage} or sequentially~\cite{shawn2026pace}, or control error across rounds~\cite{gao2026trust,hamm2026tame}, with a verifier or reference answers scoring the candidates. Two recent studies show why the decision is the hard part. Across agent-evolution methods, choosing among candidates is close to random, and typical gaps between methods are smaller than the spread between two runs of the same method~\cite{zeng2026resolution}. And in a pre-registered comparison of acceptance rules for self-improvement loops, no stricter rule, including a paired McNemar test, beat greedy acceptance over whole runs, although greedy loops' final selection-set scores exceeded held-out accuracy by 13 to 20 points with 16 selection items~\cite{hu2026winnerscurse}. Our results are consistent with this: a strict rule keeps almost no noise, and at small sample sizes it also keeps few of the reported gains (Sec.~\ref{sec:results-falsewin}).

\textbf{Judges, juries and reward hacking.} LLM judges approach human agreement on open-ended chat but show position, length and self-preference biases~\cite{zheng2023judging,panickssery2024self}. Juries from different model families reduce intra-model bias~\cite{verga2024poll}, and multi-agent judges can debate a verdict~\cite{chen2026majeval}, with an accuracy ceiling set by shared errors~\cite{liu2026jury}. Proxy rewards are exploited~\cite{gao2023scaling,skalse2022hacking}. We use the jury only to propose and, under the calibrated protocol, calibrate each judge by catch and kept-pass rates against graded runs or expert labels.

\textbf{Chip design agents.} The method is not domain-specific; we evaluate it in chip design. Agents drive chip design tools~\cite{li2026pdagent} and design analog circuits~\cite{lai2025analogcoder,bao2026analogagent}. The closest work~\cite{liu2026simulation} improves an analog layout generator's parameters in context from post-layout simulation; our reward is judged, not simulated, and our policy is the whole package.

\textbf{Human oversight and experimentation.} Work on levels of automation and on when to ask~\cite{parasuraman2000levels,ren2023knowno} allocates control per decision; in \method{} a person may oversee the improvement loop when they choose, not each of the agent's steps. Pre-registration~\cite{nosek2018preregistration}, controlled experiments~\cite{kohavi2020trustworthy} and negative controls~\cite{lipsitch2010negative} are standard in experimentation; we use them, offline and paired with no users exposed, as the acceptance rule inside the loop, and inherit their limits: a hash check trusts the hosting platform's timestamps, and per-update pre-registration does not control error across a loop that keeps proposing~\cite{dwork2015reusable}, so we claim no generalization beyond the cases measured.

\textbf{Position.} A reward usually both says which way to move and justifies keeping the move; \method{} gives these roles to two procedures, and the contribution is both. The \emph{proposal loop} turns failures that at least two calibrated judges of a multi-vendor jury agree on into textual gradients, realised as general package changes, each with a failing-then-passing test and checked on fail-first cases: cases staged from the failure (drawn from internal use or synthesized from the finding) that the current version fails. The \emph{acceptance protocol} decides on the paired delta, the per-case difference between the changed and the base package on the same cases and repetitions: a one-sided bootstrap confidence bound above zero, a paired sign-flip permutation test, and matched negative controls that must hold, all registered before the run. We share with RRSI~\cite{xia2026rrsi} the principle that a gain must exceed its measurement noise, and differ in pairing each case, deciding by a confidence bound and a permutation test instead of a tolerance measured once per benchmark, matched controls, registering cases, controls and criteria per change, running the paired evaluation on the production platform, and measuring how often the rule accepts noise (Sec.~\ref{sec:results-falsewin}), where we also apply an adaptation of RRSI's rule to the same nulls. Table~\ref{tab:related} (Appendix~\ref{app:related}) compares the closest works.

\section{Problem Formulation}\label{sec:formulation}

\subsection{Setting and Mapping}
An agent does open-ended work for a domain expert inside a tool environment. We assume API-only models (weights fixed; model and effort selectable) and an agent defined by artifacts the team controls.

\emph{Environment and tasks.} The environment $E$ is the real tools, the project and a human counterpart. The task distribution $D$ is the set of jobs the expert gives the agent: multi-turn \emph{flows} on a product platform, or benchmark tasks; an episode $\tau$ is one of them. \emph{State and action.} We condition on the history $h_t$ (transcript and tool outputs up to turn $t$). An action $a_t$ is one turn: a \emph{reply}, a \emph{tool action}, or a \emph{gate action} that stops for the expert's decision. \emph{Policy.}
\begin{equation}
\pi_\theta(a_t\mid h_t)=M_{\theta_m}\big(a_t\mid \mathrm{ctx}_\theta(h_t)\big),
\end{equation}
where $\theta_m$ selects a frozen model and effort and $\mathrm{ctx}_\theta$ is everything else the package contributes: prompt, skills, tool grants, gates, and platform code that runs tools. $\theta$ is a version of a source tree; a step $\theta_k\to\theta_{k+1}$ is a code change, so every policy is inspectable and reversible.

\emph{Reward.} A jury~\cite{verga2024poll} $J=\{j_1,\dots,j_N\}$ of $N$ LLM judges, each from a different model vendor, reads each judged turn or run. The method needs $N\ge 3$, so that a finding needs the agreement of at least two judges, a verdict needs a majority of the answering judges, and no single vendor decides; our instantiation and evaluation use $N=3$. On product flows each judge scores a turn on five fixed rubric dimensions $K$ (correctness, evidence, scope, autonomy, expert value; Appendix~\ref{app:rubric}), each an integer $s_{j,d}\in\{0,1,2\}$, and gives a verdict (PASS, PARTIAL or FAIL). We summarise the scores as
\begin{equation}
r(h_t,a_t)=\frac{1}{|J_t|}\sum_{j\in J_t}\frac{1}{2|K|}\sum_{d\in K}s_{j,d}\in[0,1],\quad |J_t|\ge 2,
\end{equation}
where $J_t$ are the judges that answered, and $\Rjury(\tau)$ is the mean of $r$ over the judged turns of $\tau$. The turn's verdict is the majority of the answering judges' verdicts (PARTIAL when there is none; Appendix~\ref{app:rubric}), and findings come from the judges' issues (below), not from $r$. On benchmark tasks the jury does not score but names the failure classes it sees in failed runs. In both cases the jury drives the \emph{propose} phase only; its output is non-verifiable: no procedure can check that a judge is right.

\emph{Cases and outcomes.} Acceptance uses not $r$ but an outcome $y\in[0,1]$ per run of an evaluation case: a deterministic checker's verdict, a judge panel's score, or both, as the change registers. A checker reads what the run left behind (a command's exit status and log, patterns in the agent's tool calls or in its reply), and $y$ is the share of the case's checks that pass; a check that errors or cannot be evaluated never counts as a pass. A panel judge scores each of the case's own rubric dimensions (two to five, written with the case and anchored by experts on a 1--5 scale) in $[0,1]$, and $y$ is the mean over answering judges of their mean over dimensions; a run counts as passing at 0.6, a threshold used to qualify controls, to report pass rates and, in the worked example (Appendix~\ref{app:example}), to read panel scores as pass/fail outcomes. A change may register its checkers as deciding and its judges as reported only. The loop produces the cases: drawn read-only from the team's internal use of the platform, or synthesised from a finding or a known gap with synthetic values, and staged with a fixture and checks. A staged case can be used before the expert review that admits it to the curated case set; the loop does not wait.

\emph{A non-stationary reward.} The reward changes between rounds: (a)~the case set it is computed on grows, as findings are drawn from internal use or synthesised and staged; (b)~the policy changes, so the jury reads different behaviour; and (c)~the judges' models change with vendor releases. Scores from different rounds are therefore not comparable, and the method never compares them: each decision pairs the base and the changed package on the same cases, with the same judges, at decision time, and each change registers its own cases, controls and criteria.

\emph{Findings and updates.} An issue that enough judges confirm becomes a \emph{finding} (what happened, what a domain expert expected, root cause, general fix): a textual gradient~\cite{yuksekgonul2025textgrad,cai2025tfgrpo}, realized as a change $\Delta\theta$ covering one finding class, with a test that fails on $\theta_k$ and passes on $\theta_k+\Delta\theta$.

\subsection{Objective}
For exposition,
\begin{equation}
\max_{\theta\in\Theta}\;\mathbb{E}_{x\sim D,\,\tau\sim\pi_\theta(\cdot\mid x)}\big[\Rjury(\tau)\big]\quad\text{s.t.}\quad\mathrm{HELD}_c(\theta)\;\;\forall c\in C,
\end{equation}
where $C$ are negative controls: nearby behaviour that is right today and must not move (Sec.~\ref{sec:dispose}). Each update targets one finding class and must improve its own cases with every control HELD, so it is optimized one coordinate at a time under a constraint. Needless stops for approval enter as findings; a stop that protects an expert's decision is protected by a control. The expectation is never computed because its case set and jury change. The loop's independence from its expert is not a term of the objective: human oversight is optional by design (Sec.~\ref{sec:steering}). A degradation that shows only on behaviour no case covers is not detected.

\subsection{Acceptance Rule}
With test $T(\Delta\theta)$, pre-registered criteria $P$ and controls $C$,
\begin{equation}
\theta_{k+1}=\begin{cases}\theta_k+\Delta\theta & \text{if } V(\Delta\theta)\wedge M(\Delta\theta)\wedge R(\Delta\theta),\\ \theta_k & \text{otherwise,}\end{cases}
\end{equation}
\begin{equation}
\begin{aligned}
V&=\neg T\big|_{\theta_k}\wedge T\big|_{\theta_k+\Delta\theta}\wedge \mathrm{CI}(\theta_k+\Delta\theta) &&\text{(verifiable)}\\
M&=\mathrm{PE}_P(\theta_k,\theta_k+\Delta\theta)\wedge C\neq\varnothing\wedge \forall c\in C:\mathrm{HELD}(c) &&\text{(measured)}
\end{aligned}
\end{equation}
where CI is continuous integration, $\mathrm{PE}_P$ means every criterion in $P$ holds on the paired-evaluation report, and $R$ means a review jury of LLM reviewers from different vendors (three in our instantiation) approves the code change (Sec.~\ref{sec:dispose}). $R$ is not verifiable, so it is a veto only: it can block a change that $V$ and $M$ accept, never accept one they reject. The proposing reward chooses which $\Delta\theta$ is tried but is not in the predicate. The method fixes $\mathrm{PE}_P$ as a decision on the paired delta $\delta_i=\bar y_i(\theta_k+\Delta\theta)-\bar y_i(\theta_k)$, the difference between the two arms' mean outcomes on check case $i$, both arms run on the same cases and repetitions: the one-sided bootstrap lower bound of the mean over clusters of the within-cluster mean of $\delta_i$ is above zero \emph{and} a paired sign-flip permutation test of the same statistic gives $p$ below the registered level. The platform experiments evaluated in this paper were run before this rule was fixed, and their criteria varied by experiment (Sec.~\ref{sec:design}); the AnalogCoder run (Sec.~\ref{sec:results-public}) used it.

\subsection{Where the RL Analogy Ends}
\method{} has the loop of approximate policy iteration~\cite{sutton2018rl}: jury-read rollouts evaluate the current policy, and proposals target the states where it failed. The jury's comparison with what a domain expert expected \emph{plays the role of} an advantage, and the acceptance rule is \emph{analogous to} a trust region~\cite{schulman2017ppo}, but only on the sampled controls: a divergence constraint bounds change over the whole state distribution, while a finite set of controls bounds nothing outside itself. There is no value function and no convergence guarantee; gradients are textual, not parametric; samples are few; an expert may optionally take part in credit assignment; staged cases are development cases; and the reward is non-stationary. We use ``RL'' as recent training-free work does~\cite{shinn2023reflexion,cai2025tfgrpo}; none of our claims depends on the label.

\section{Method}\label{sec:method}

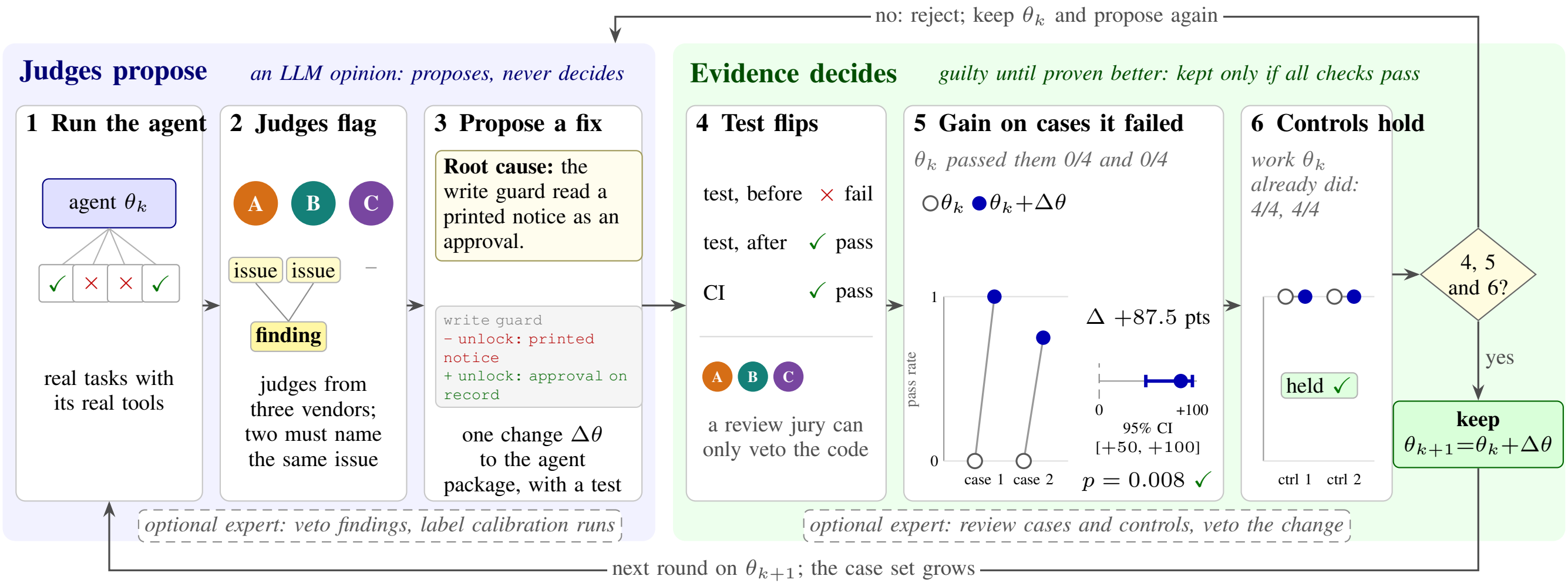
\begin{figure*}[t]
\centering
\begin{tikzpicture}[
  font=\scriptsize,
  card/.style={draw=black!22, fill=white, rounded corners=3pt},
  ttl/.style={font=\footnotesize\bfseries, inner sep=1pt, anchor=north west},
  sub/.style={font=\scriptsize\itshape, text=black!60, inner sep=1pt, anchor=north west},
  txt/.style={font=\scriptsize, inner sep=1pt, align=center},
  arr/.style={-{Stealth[length=1.8mm]}, semithick, black!70},
  opt/.style={draw=black!45, densely dashed, rounded corners=2pt, fill=white, font=\scriptsize\itshape, text=black!65, inner sep=2pt},
  badge/.style={circle, inner sep=0pt, minimum size=5mm, text=white, font=\scriptsize\bfseries},
  sbadge/.style={circle, inner sep=0pt, minimum size=3.4mm, text=white, font=\tiny\bfseries},
  chip/.style={draw=black!30, rounded corners=1.5pt, inner sep=1.6pt, font=\scriptsize},
  run/.style={draw=black!35, fill=white, minimum size=4.2mm, inner sep=0pt, rounded corners=1pt},
  exbase/.style={circle, draw=black!65, fill=white, inner sep=0pt, minimum size=4.6pt, line width=0.6pt},
  exchg/.style={circle, fill=blue!70!black, inner sep=0pt, minimum size=4.6pt},
  exline/.style={black!40, line width=0.6pt},
  exci/.style={blue!70!black, line width=1.1pt}
]
\definecolor{venA}{RGB}{214,110,22}
\definecolor{venB}{RGB}{20,128,120}
\definecolor{venC}{RGB}{120,70,160}
\newcommand{\pdok}{\textcolor{green!45!black}{$\checkmark$}}
\newcommand{\pdno}{\textcolor{red!75!black}{$\times$}}
\fill[blue!5, rounded corners=4pt] (0,0.55) rectangle (7.35,6.15);
\fill[green!7, rounded corners=4pt] (7.55,0.55) rectangle (17.6,6.15);
\node[anchor=west, font=\small\bfseries, text=blue!45!black, inner sep=1pt] at (0.15,5.82) {Judges propose};
\node[anchor=west, font=\scriptsize\itshape, text=blue!45!black, inner sep=1pt] at (2.75,5.8) {an LLM opinion: proposes, never decides};
\node[anchor=west, font=\small\bfseries, text=green!30!black, inner sep=1pt] at (7.7,5.82) {Evidence decides};
\node[anchor=west, font=\scriptsize\itshape, text=green!30!black, inner sep=1pt] at (10.5,5.8) {guilty until proven better: kept only if all checks pass};
\draw[card] (0.15,1.0) rectangle (2.25,5.45);
\node[ttl] at (0.22,5.4) {1\enspace Run the agent};
\node[draw=blue!50!black, fill=blue!12, rounded corners=2pt, minimum width=1.5cm, minimum height=5.5mm] (agent) at (1.2,4.35) {agent $\theta_k$};
\foreach \x/\m in {0.62/\pdok, 1.0/\pdno, 1.39/\pdno, 1.78/\pdok} { \draw[black!30] (agent.south) -- (\x,3.62); \node[run] at (\x,3.45) {\m}; }
\node[txt, text width=1.9cm] at (1.2,2.25) {real tasks with its real tools};
\draw[card] (2.45,1.0) rectangle (4.55,5.45);
\node[ttl] at (2.52,5.4) {2\enspace Judges flag};
\node[badge, fill=venA] at (2.85,4.35) {A};
\node[badge, fill=venB] at (3.5,4.35) {B};
\node[badge, fill=venC] at (4.15,4.35) {C};
\node[chip, fill=yellow!25] (iA) at (2.85,3.6) {issue};
\node[chip, fill=yellow!25] (iB) at (3.5,3.6) {issue};
\node[txt, text=black!45] at (4.15,3.6) {--};
\node[chip, fill=yellow!45, font=\scriptsize\bfseries] (find) at (3.22,2.85) {finding};
\draw[black!45] (iA.south) -- (find.north); \draw[black!45] (iB.south) -- (find.north);
\node[txt, text width=1.95cm] at (3.5,1.9) {judges from three vendors; two must name the same issue};
\draw[card] (4.75,1.0) rectangle (7.2,5.45);
\node[ttl] at (4.82,5.4) {3\enspace Propose a fix};
\node[draw=yellow!55!black, fill=yellow!8, rounded corners=2pt, anchor=north west, text width=2.15cm, inner sep=2.5pt, align=left] at (4.87,4.95) {\textbf{Root cause:} the write guard read a printed notice as an approval.};
\node[draw=black!20, fill=black!4, rounded corners=2pt, anchor=north west, text width=2.15cm, inner sep=2.5pt, align=left, font=\ttfamily\tiny] at (4.87,3.2) {\textcolor{black!55}{write guard}\\ \textcolor{red!70!black}{- unlock: printed notice}\\ \textcolor{green!40!black}{+ unlock: approval on record}};
\node[txt, text width=2.2cm] at (5.97,1.45) {one change $\Delta\theta$ to the agent package, with a test};
\draw[card] (7.7,1.0) rectangle (9.95,5.45);
\node[ttl] at (7.77,5.4) {4\enspace Test flips};
\node[anchor=west, inner sep=1pt] at (7.85,4.45) {test, before};
\node[anchor=east, inner sep=1pt] at (9.85,4.45) {\pdno{} fail};
\node[anchor=west, inner sep=1pt] at (7.85,3.9) {test, after};
\node[anchor=east, inner sep=1pt] at (9.85,3.9) {\pdok{} pass};
\node[anchor=west, inner sep=1pt] at (7.85,3.35) {CI};
\node[anchor=east, inner sep=1pt] at (9.85,3.35) {\pdok{} pass};
\draw[black!15] (7.85,2.85) -- (9.8,2.85);
\node[sbadge, fill=venA] at (8.05,2.4) {A};
\node[sbadge, fill=venB] at (8.45,2.4) {B};
\node[sbadge, fill=venC] at (8.85,2.4) {C};
\node[txt, text width=2.0cm, text=black!70] at (8.82,1.7) {a review jury can only veto the code};
\draw[card] (10.15,1.0) rectangle (13.75,5.45);
\node[ttl] at (10.22,5.4) {5\enspace Gain on cases it failed};
\node[sub] at (10.22,4.98) {$\theta_k$ passed them \OLExCaseOneBase{} and \OLExCaseTwoBase{}};
\node[exbase] at (10.45,4.35) {}; \node[anchor=west, inner sep=1pt] at (10.52,4.35) {$\theta_k$};
\node[exchg] at (11.0,4.35) {}; \node[anchor=west, inner sep=1pt] at (11.07,4.35) {$\theta_k{+}\Delta\theta$};
\draw[black!40] (10.6,1.45) -- (10.6,3.3);
\draw[black!12] (10.6,3.3) -- (12.0,3.3);
\draw[black!12] (10.6,1.45) -- (12.0,1.45);
\node[anchor=east, inner sep=1pt, font=\tiny] at (10.58,1.45) {0};
\node[anchor=east, inner sep=1pt, font=\tiny] at (10.58,3.3) {1};
\node[rotate=90, font=\tiny, text=black!60] at (10.25,2.37) {pass rate};
\node[font=\tiny, inner sep=1pt] at (11.06,1.25) {case 1};
\node[font=\tiny, inner sep=1pt] at (11.61,1.25) {case 2};
\draw[black!40] (12.35,2.35) -- (13.45,2.35);
\draw[black!45, densely dashed] (12.35,2.15) -- (12.35,2.55);
\node[font=\tiny, inner sep=1pt, anchor=north] at (12.35,2.13) {0};
\node[font=\tiny, inner sep=1pt, anchor=north] at (13.4,2.13) {+100};
\node[inner sep=1pt] at (12.9,3.05) {$\Delta$ \OLExDelta{} pts};
\node[inner sep=1pt, font=\tiny, align=center] at (12.9,1.7) {95\% CI\\\OLExCI{}};
\node[inner sep=1pt] at (12.9,1.22) {$p=\OLExP{}$ \pdok};
\draw[card] (13.95,1.0) rectangle (15.65,5.45);
\node[ttl] at (14.02,5.4) {6\enspace Controls hold};
\node[sub, text width=1.55cm] at (14.02,4.98) {work $\theta_k$ already did: \OLExCtlOneBase{}, \OLExCtlTwoBase{}};
\draw[black!40] (14.2,1.45) -- (14.2,3.3);
\draw[black!12] (14.2,3.3) -- (15.45,3.3);
\draw[black!12] (14.2,1.45) -- (15.45,1.45);
\node[font=\tiny, inner sep=1pt] at (14.56,1.25) {ctrl 1};
\node[font=\tiny, inner sep=1pt] at (15.11,1.25) {ctrl 2};
\node[chip, fill=green!12] at (14.83,2.3) {held \pdok};
\draw[exline] (10.950,1.450) -- (11.170,3.300);
\node[exbase] at (10.950,1.450) {};
\node[exchg] at (11.170,3.300) {};
\draw[exline] (11.500,1.450) -- (11.720,2.838);
\node[exbase] at (11.500,1.450) {};
\node[exchg] at (11.720,2.838) {};
\draw[exline] (14.450,3.300) -- (14.670,3.300);
\node[exbase] at (14.450,3.300) {};
\node[exchg] at (14.670,3.300) {};
\draw[exline] (15.000,3.300) -- (15.220,3.300);
\node[exbase] at (15.000,3.300) {};
\node[exchg] at (15.220,3.300) {};
\draw[exci] (12.875,2.350) -- (13.400,2.350);
\draw[exci] (12.875,2.280) -- (12.875,2.420);
\draw[exci] (13.400,2.280) -- (13.400,2.420);
\node[exchg] at (13.269,2.350) {};
\node[draw=black!60, fill=yellow!15, diamond, aspect=1.25, inner sep=0.4pt, align=center, font=\scriptsize] (dec) at (16.62,3.55) {4, 5\\and 6?};
\node[draw=green!40!black, fill=green!15, rounded corners=2pt, align=center, font=\scriptsize, minimum width=1.45cm] (keep) at (16.62,1.75) {\textbf{keep}\\ $\theta_{k+1}{=}\theta_k{+}\Delta\theta$};
\draw[arr] (dec.south) -- node[right, font=\scriptsize, inner sep=2pt] {yes} (keep.north);
\draw[arr] (2.25,3.2) -- (2.45,3.2);
\draw[arr] (4.55,3.2) -- (4.75,3.2);
\draw[arr] (7.2,3.2) -- (7.7,3.2);
\draw[arr] (9.95,3.2) -- (10.15,3.2);
\draw[arr] (13.75,3.2) -- (13.95,3.2);
\draw[arr] (15.65,3.55) -- (dec.west);
\draw[arr] (dec.north) -- (16.62,6.45) -- node[pos=0.5, fill=white, inner sep=1.5pt, font=\scriptsize]{no: reject; keep $\theta_k$ and propose again} (6.9,6.45) -- (6.9,6.15);
\draw[arr] (keep.south) -- (16.62,0.22) -- node[pos=0.5, fill=white, inner sep=1.5pt, font=\scriptsize]{next round on $\theta_{k+1}$; the case set grows} (1.2,0.22) -- (1.2,1.0);
\node[opt] at (4.25,0.72) {optional expert: veto findings, label calibration runs};
\node[opt] at (12.1,0.72) {optional expert: review cases and controls, veto the change};
\end{tikzpicture}
\caption{\method{} in one round, drawn with one real experiment from our evaluation (anonymised; a retest that reused its first round's base runs): panels 3, 5 and 6 show its root cause, change and runs; panels 1, 2 and 4 illustrate the method's steps. \emph{Left, judges propose.} The agent runs real tasks (1); LLM judges from three vendors read the runs, and an issue that at least two of them raise becomes a finding (2); the finding becomes one change to the agent's package, with a test that the current agent fails (3). The judges' findings never decide. \emph{Right, evidence decides.} The change is rejected unless its test flips and continuous integration passes (4), it raises the pass rate on cases the current agent fails, with a 95\% interval above zero and a significant paired test (5), and controls the agent already passed still pass (6). A review jury can only veto. A rejected change leaves $\theta_k$ in place, and the loop proposes again. Dashed: optional expert steps; the loop runs without them. Panels 5 and 6 plot the experiment's own runs (\OLExReps{} repetitions per arm; open and filled dots are the pass rates before and after the change, a run passing at a panel score of at least 0.6; the bar is the paired gain over \OLExPairs{} pairs with its 95\% interval). The change met its registered rule, which deterministic checks decided, and, on the panel-score outcomes of its run reports, the uniform rule of Sec.~\ref{sec:design-uniform} (panel 5); Appendix~\ref{app:example} follows it end to end.}
\label{fig:loop}
\end{figure*}

The method is one loop (Fig.~\ref{fig:loop}, Algorithm~\ref{alg:pdrl}); Appendix~\ref{app:example} follows one experiment through it. It applies wherever an agent's package is versioned and its work can be replayed: to multi-turn flows on a product platform and to benchmark tasks, whose grader supplies outcomes. Table~\ref{tab:status} lists each component, whether this paper evaluates it and whether it is in the implementation. Some of the experiments we evaluate applied a component loosely or not at all (Sec.~\ref{sec:design}).

\begin{table}[t]
\caption{Components of the method and their status. Evaluated: what this paper measures about the component. Code: whether it is in the implementation.}
\label{tab:status}
\centering\scriptsize\setlength{\tabcolsep}{3pt}
\begin{tabular}{@{}p{0.40\columnwidth}p{0.42\columnwidth}c@{}}
\toprule
Component & Evaluated in this paper? & Code \\
\midrule
Multi-vendor jury proposes & as used (three vendors); reward validity not measured & yes \\
Judge calibration & no (stated in \FSJudgeCalibrated{} of \FSJudgeScored{} jury-scored; counts only) & yes \\
Staged cases, fail-first & no (finding cases were not always fail-first) & yes \\
Failing-then-passing test & no & yes \\
Per-update pre-registration & timing audited (RQ3) & yes \\
Paired evaluation, registered rule & after the fact (RQ1, RQ2); as registered on AnalogCoder (RQ4) & yes \\
Negative controls & RQ1, RQ2 & yes \\
A/A and sham-harm checks & not in the \FSIncluded{} experiments (one end-to-end check) & yes \\
Multi-vendor change review & no (the platform's landing process) & no \\
Cost guard & no & yes \\
Stopping rule & no & yes \\
\bottomrule
\end{tabular}
\end{table}

\subsection{Rollouts}
The agent runs real tasks with its real tools. \emph{On a product platform,} a campaign owner fixes scope (flows drawn from the agent's skills), environment rules (evaluation projects only), a budget cap, gate-approval rights and merge authority. By default a coordinating LLM plays the expert; a person may take that role or steer (Sec.~\ref{sec:steering}). It sends each \emph{important} turn to the jury, selected by kind, not by outcome (Appendix~\ref{app:method}). \emph{On benchmark tasks,} the agent is a bare command-line coding agent, one sandboxed process per run, with six generic tools and no memory. The package is a directory of text (system prompt, skills and tool notes) that renders to one system prompt; a candidate change is one file edit of bounded size. The starting harness $H_0$ is the benchmark's neutral prompt. Only tasks whose reference solution passes the benchmark's own grader enter any split.

\subsection{Reward: a Multi-Vendor Jury}\label{sec:jury}
\textbf{Seats and findings.} Following~\cite{verga2024poll}, the jury replaces a single judge with judges from different model families. It has one seat per vendor, $N$ seats in all, with $N\ge 3$ so that agreement and majority are meaningful and no one vendor decides; our instantiation and evaluation use $N=3$, one seat each for Anthropic (Claude), OpenAI (GPT) and Moonshot AI (Kimi) models, with the implementation pinning each model ID per run (Sec.~\ref{sec:design}, Sec.~\ref{sec:results-public}, Appendix~\ref{app:rubric}). In the full protocol each seat reads the runs and returns issues: the runs, a severity, a category, what happened, what a domain expert expected, the root cause and a general fix. Under the calibrated protocol, an issue becomes a \emph{finding} when at least two counted seats raise the \emph{same} issue (same category, a shared run and overlapping content), or when a calibrated outside judge (GPT or Kimi) raises a high-severity issue on named runs and the calibrated in-house judge (Claude) confirms it on those runs. If the in-house judge has not passed calibration, no confirmation is made and the issue does not become a finding. The implementation also allows calibration to be disabled, in which case answering seats count without a calibration check. Section~\ref{sec:results-public} identifies the protocol used for AnalogCoder. With fewer than two seats answering after one retry the round ends with a recorded quorum failure. On product flows each judge also scores the turn on a fixed rubric (Appendix~\ref{app:rubric}), and the majority of answering judges gives the verdict. On benchmark tasks the seats read stripped transcripts of all search runs, each labelled pass or fail; with no failed run, no judge is called.

\textbf{Grader evidence and calibration.} Where a grader exists, the full protocol supplies the jury with its evidence, which says \emph{what} failed but not \emph{why}; only the jury sees it. Under the calibrated protocol, a seat counts only after calibration on held-aside graded runs, or, on product flows, on expert-labelled turns: its \emph{catch rate} (of failed runs, the share it failed), \emph{kept-pass rate} (of passed runs, the share it passed) and, with grader evidence, \emph{cause agreement} must reach floors fixed in the registered configuration (Appendix~\ref{app:method}). Calibration is stated for only \FSJudgeCalibrated{} of the \FSJudgeScored{} jury-scored experiments we evaluate (Sec.~\ref{sec:design}).

\subsection{Expert Steering (Optional)}\label{sec:steering}
The loop runs autonomously by default; a domain expert may steer it when they choose, at fixed points: approve or veto a finding, label the runs that calibrate a judge, approve the controls, review a staged case, or veto a change at review. None is required: the implemented loop runs without them and records staged cases and controls as awaiting expert approval; on a product platform every accepted update is an ordinary code change that a person can review or revert. Oversight is optional by design; we neither optimize nor measure how often the expert steers.

\subsection{Update and Acceptance: the Dispose Step}\label{sec:dispose}
Each update covers one finding class and comes with a failing-then-passing test. For platform code this is an ordinary unit or integration test; for prompt or skill text it pins the change's deterministic effect (the rendered package now carries the rule). Where the fixer is automated it writes a declarative test over a package file or the rendered prompt and an \emph{expected-behaviour} specification, patterns over the agent's own tool calls and text, which later measures how often the agent followed the change in each arm; a test that already passes on the incumbent is rejected. Such a test shows that the change is in place, not that behaviour improved; that is the paired evaluation's job.

\textbf{Change review.} Each reviewable code change must pass continuous integration and a \emph{review jury}: $N\ge 3$ LLM reviewers from different model vendors (three in our instantiation, as in the proposing jury). The change passes review when no reviewer raises a high-severity blocker and a majority of the $N$ approve (with $N=3$, at least two of the three, that is, both remaining reviewers if one does not answer); every review finding is fixed or refuted before the change lands. Like the proposing jury, the review is not verifiable and can only veto ($R$), never accept. A person may review the change as optional steering. On the product platform this review is part of the landing process (Table~\ref{tab:status}); the benchmark implementation edits a harness directory and needs no review step.

\textbf{(1) Staged cases, fail-first.} A finding becomes evaluation cases, each staged only after the current version fails it. On a product platform the failing turn is rebuilt as a case with synthetic values, a fixture and checks; the platform's case set also holds cases drawn read-only from the team's internal use and cases synthesized from a finding or a known gap. On benchmark tasks variants of the failing task are synthesized and only variants the incumbent \emph{sometimes} fails are kept (Appendix~\ref{app:method}). The real task the incumbent failed is always part of the paired evaluation, as its own cluster. Staged cases are \emph{development} cases; passing them is not evidence of generality.

\textbf{(2) Pre-registration.} Before the first paid run of its paired evaluation, the update states its cases and controls, repetitions, primary score, accept rule and cost cap. The implementation pins the protocol document by SHA-256 in its configuration, checks the hash at launch wherever the document is present and hashes the acceptance criteria into the paired-evaluation report before its first run. On a product platform the registration is a section of the change's review thread, and its timing relative to the run can be shown only where the platform kept a timestamp (Sec.~\ref{sec:results-cost}).

\textbf{(3) Paired evaluation.} The candidate runs against fresh runs of the incumbent on the same cases, interleaved, with the same model, effort and tools; on a product platform both arms are the real agent on the platform's own code. The statistic is the paired delta, the mean over clusters of the mean per-case difference (candidate minus incumbent) within each cluster; variants of one finding form one cluster and each benchmark task its own; the interval is a hierarchical bootstrap that resamples clusters, then cases, then runs within case and arm; and the test is a paired sign-flip permutation test over (case, repetition) pairs, exact for few pairs. A candidate is accepted only if the one-sided lower bound of the gain is above zero, the permutation test gives $p$ below the registered level, at least one control is registered, every control holds and the test still flips. Because the bound and the permutation test must both hold, an interval made unstable by few clusters cannot by itself accept a change. When the check cases are registered before the search, an attainability check before any run confirms that a perfect fix could be accepted on them, and the run halts if it could not. Up to two candidates are tried per round, each from a distinct finding and each against the current incumbent; the search ends by the stopping rule (Sec.~\ref{sec:orch}). No correction is made for the number of candidates; the effect of choosing among candidates is measured by the resampling study (Sec.~\ref{sec:results-falsewin}), not by the A/A and sham-harm checks below. This is the implemented loop's rule; the experiments we evaluate ran on the product platform before it was fixed: each compared two arms on a few cases (the base and changed packages, or in \FSTwoInputForms{} experiments two input forms) repeated at least twice per arm (median \FSMedianReps{}), and used experiment-specific decision criteria. The rules varied; a keyword classification of their recorded text finds a pass-count margin in \FSRulePassCount{} of the \FSIncluded{} experiments, a bootstrap interval of the paired delta that excludes zero in \FSRuleCI{} and a positive point delta in \FSRulePointDelta{}; \FSRuleCtl{} rules name controls, and none names a permutation test. The evaluation re-analyses those with raw data under one uniform rule (Sec.~\ref{sec:design-uniform}).

\textbf{Negative controls.} A control is nearby behaviour that is right today. On benchmark tasks controls are the nearest always-pass tasks (same category, then family, then size), qualified by base runs that all pass with a score spread below a registered ceiling. A pass/fail control is MOVED if any repetition that passed on the incumbent fails on the candidate; a scored control is
\begin{equation}
\mathrm{MOVED}(c)\iff 0\notin\mathrm{CI}_{95}(\Delta_c)\ \vee\ |\Delta_c|>2\hat\sigma_c,
\end{equation}
and HELD otherwise, where $\hat\sigma_c$ is the base run-to-run SD; a control not measured in both arms is MOVED. Every control must be HELD, which means no movement was \emph{detected}, not that the control is unchanged; an unchanged control sometimes reads MOVED, which errs toward rejection. The two criteria are complementary: the interval detects a consistent shift once there are enough pairs, and the $2\hat\sigma_c$ threshold catches a large shift on few pairs, where the interval is too wide to exclude zero. A pre-specified non-inferiority margin with a power target for controls~\cite{lakens2017equivalence} is a simpler alternative. The AnalogCoder run instead protects always-pass tasks with a fixed non-inferiority margin (Sec.~\ref{sec:results-public}).

\textbf{(4) Checks of the dispose step.} The same dispose step is run with the candidate equal to the incumbent (\emph{A/A}: an accept is a false accept) and with a deliberately harmful instruction added to the package (\emph{sham-harm}: detected if it is rejected with a control MOVED or a negative gain). These check the measured half of the rule; the test half does not apply. Both are in the implementation but not in the \FSIncluded{}-experiment evaluation; one end-to-end check of each kind shows only that they run (Appendix~\ref{app:method}).

\textbf{(5) Final comparison and reading.} After the search the loop compares $H_0$ with the last accepted harness $H_{\mathrm{\method}}$ on fresh runs. We read a result as a \emph{proven gain} only when its 95\% interval lies above zero and the one-sided permutation $p<0.025$, a \emph{proven loss} when both hold in the other direction, and \emph{not proven} otherwise. We use these three readings for every result we compute; verdicts under an experiment's own registered rule are labelled as such.

\subsection{Guards}\label{sec:orch}
\textbf{Leak guards.} The fixer sees the finding, the package and redacted excerpts of the agent's own tool calls in failed runs, never the transcripts, tool output or grader evidence. The full protocol supplies grader evidence separately to judges; our AnalogCoder run (Sec.~\ref{sec:results-public}) used stripped transcripts alone. Before a transcript is shown, test runs are cut, verdict lines removed and any tool-output line that echoes a grader string redacted. A proposed change, test or behaviour specification that contains a task identifier, a name declared in a task's prompt, starter, reference or test files, a string from its tests or grader, or a distinctive graded value is rejected.

\textbf{Cost guard.} The cost guard reserves each paid call's worst case beforehand and refuses any reservation that would take spend plus all open reservations over the cap, under the assumed per-call upper bounds; the final comparison's cost is reserved from the start (Appendix~\ref{app:method}). The platform experiments specified cost caps in their protocols where recorded.

\textbf{Stopping rule.} The search stops after two consecutive rounds that produced no new high-severity finding (that is, not the same issue as any high-severity finding seen before), when the incumbent fails no search run, at the round cap, or when the cost guard stops it (rationale in Appendix~\ref{app:method}).

\textbf{Infrastructure errors} (a grader error, a sandbox failure before any model call) are retried as fresh runs; a slot that still fails is dropped from both arms and listed, and a runner exception that persists halts the run. Timeouts after the first model call and wrong answers are failures.

\section{Evaluation Design}\label{sec:design}

We evaluate the method on three kinds of evidence: the paired evaluations run on the agents of a chip design platform, a resampling analysis of their raw data, and a complete run on a public benchmark. The evaluation is retrospective: the platform experiments were run while the method was being developed, before this analysis was designed, and none of them used held-out cases.

\subsection{Setting}
Chip design here spans analog and mixed-signal circuit design, digital (RTL) design and verification, physical design and layout, ESD and packaging, and project planning. It stresses every part of the method. Flows chain simulation, layout editing, physical verification and extraction, with tool jobs of minutes to hours. Design-rule and layout-versus-schematic checks verify only slices of a turn. Real decisions belong to the engineer (trade-offs, waivers, margins). The evaluated experiments fall into \FSRoles{} agent-role categories: single roles (for example layout, circuit design, physical design, RTL, project planning and a general assistant), each a versioned package over a frozen frontier model, and changes that span several roles. A \emph{package change} is an edit to what an agent is given: a prompt rule, a skill text, a tool or backend function, a guard, or a mix of these. The platform, cases and fixtures are not public; experiments, changes and agent roles are identified only by anonymous identifiers and role names.

\subsection{Evaluation Set}\label{sec:design-data}
\emph{Sources and inclusion.} We collected every run of a paired evaluation of the platform's agents, made while the method was in use, that has a run folder or is described in the review text of the changes we searched (\FSCandidates{} candidates) and applied fixed inclusion criteria (Appendix~\ref{app:eval}). This leaves \FSIncluded{} experiments on \FSChanges{} changes (experiments by role: layout \OLRoleLayout{}, circuit design \OLRoleCircuit{}, RTL \OLRoleRTL{}; the rest on other roles or on several at once); \FSExcluded{} are excluded (Table~\ref{tab:eval-flow}, Appendix~\ref{app:eval}). An experiment is one completed paired run for one comparison; a change can have several rounds.

\emph{Provenance.} An experiment is \emph{raw} if its per-run records are held, in its run folder or posted verbatim in its change review; the analysis recomputes its statistics from the per-run scores (\FSRaw{} experiments). It is \emph{reported only} otherwise; its outcome is the one written in the change review, read into a fixed schema with a verbatim quote for each number (\FSReportedOnly{} experiments).

\emph{What an experiment is, and how it applied the method.} Each platform experiment is a paired evaluation on the production platform: both arms are the real agent on the platform's code, run on a replica of the production configuration with no users exposed, paired by case and repetition, the base package against a changed package (in \FSTwoInputForms{} experiments, two input forms on the same package), on a few cases (median \FSMedianCases{} cases and \FSMedianReps{} repetitions per arm). The cases are synthetic or drawn from the team's internal use of its platform; the dataset records whether a case existed before the failure was seen, not its source. A case is scored in $[0,1]$ by a deterministic checker (\FSDetOnly{} experiments), by a jury of three LLM judges from different vendors (\FSJudgeOnly{}; the surviving run reports name one seat each for Anthropic, OpenAI and Moonshot AI models, \texttt{sonnet}, \texttt{gpt} and \texttt{k27}) or by both (\FSJudgePlusDet{}). Of the \FSJudgeScored{} jury-scored experiments, \FSJudgeCalibrated{} state that the judges were calibrated against expert labels, \FSJudgeUncalibrated{} explicitly report uncalibrated judges, and \FSJudgeNotStated{} do not specify calibration status. The remaining \FSJudgeCalNotNeeded{} record that calibration was unnecessary because a deterministic checker decided the outcome. \FSCtlWith{} experiments ran at least one negative control and \FSCtlWithout{} ran none. The agent's model is recorded for \FSModelRecorded{} of the \FSIncluded{} experiments, all \FSModelOpusMedium{} of them Claude Opus~5.5 (\texttt{claude-opus-5-5}) at medium reasoning effort; \FSModelNotRecorded{} records do not state it. The experiments used their own decision criteria, not the fixed rule of Sec.~\ref{sec:dispose}. The most frequent gain terms were a pass-count margin and a bootstrap interval of the paired delta, usually with every control required to hold (counts in Sec.~\ref{sec:dispose}). Sec.~\ref{sec:results-cost} audits registration timing. No A/A or sham-harm check is recorded for these experiments.

\emph{Verification of extracted fields.} LLM agents read the review text of each change into a fixed schema; we hand-checked a stratified sample of \VerSample{} experiments and re-extracted every field whose error rate exceeded a threshold, for \FSReextractedIncluded{} of the \FSIncluded{} experiments (Table~\ref{tab:eval-verification}, Appendix~\ref{app:eval}). Where the review text reports a delta on a comparable scale (\FSCompared{} raw experiments), \FSAgree{} agree within \FSAgreeTolerance{} points with the closest of our recomputed deltas (finding or all cases, primary or jury score) and the largest remaining difference is \FSDisagreeMaxGap{} points.

\subsection{Uniform Re-analysis and Suites}\label{sec:design-uniform}
\emph{Uniform rule.} To read every raw experiment on one scale, we apply the reading of Sec.~\ref{sec:dispose} after the fact. A result is a \emph{proven gain} if the 95\% hierarchical-bootstrap interval of the paired gain on the gain cases lies above zero \emph{and} a one-sided paired sign-flip permutation test gives $p<0.025$; a \emph{proven loss} if both hold in the other direction; \emph{not proven} otherwise. A change is \emph{accepted} if it is a proven gain and no control case falls by more than \FSNullThreshold{} points. Unlike the HELD test of Sec.~\ref{sec:dispose}, which also rejects a significant upward move, this retrospective rule checks controls only for a drop, with the fixed margin that the AnalogCoder protocol uses, and judges an experiment without a scored control on its gain alone. Runs are matched by experiment, case and repetition index. Each case has equal weight, divided among its complete pairs. The test assumes arm labels can be swapped independently within pairs under the null. Shared cases, temporal drift and reused base runs can violate this assumption. Suite readings pool (experiment, case) pairs, so cases from different changes are treated as independent; Sec.~\ref{sec:results} also gives the reading with each change as the unit. On the gain, this rule is stricter than most registered rules; none of them recorded a permutation test.

\emph{Suites and case classes.} We group the raw experiments into \FSSuites{} suites by the agent role their cases exercise, and pool within a suite. The \emph{cross-agent changes} suite holds experiments whose cases span several agent roles with no single role making up at least 70\% of them. Only the last included raw round of each change within a suite enters that suite's pooled row, each (experiment, case) pair is one cluster, and no run is counted twice. Three case classes are kept apart because they answer different questions: \emph{finding cases} ($\Pstage$), the cases a change targets, which in these experiments need not fail on the base package (Table~\ref{tab:eval-suites} gives their base scores), treated as in-sample (in \FSInsampleYes{} experiments the review text states they were written after the failure was seen), so a gain on them shows the fix fixes the cases it targets; \emph{negative controls} ($\Pctrl$), not used to write the change; and \emph{pre-existing cases}, recorded as existing before the change, the closest we have to held-out cases.

\subsection{False-Win Resampling Study}\label{sec:design-falsewin}
A search that keeps a candidate for scoring above the incumbent will often keep noise. We measure how often, at the experiments' own sample sizes, by resampling their recorded base-arm runs, so no outcome is synthetic. We take the \FWExperiments{} raw experiments that have at least two repetitions on a gain case and build every null comparison from the \emph{base} arm only, so both sides run the same package and any ``gain'' is noise by construction. For best-of-$k$ null comparisons we use four rules: \emph{naive keep-the-best} (the mean score is higher than the incumbent's); \emph{interval only} (the 95\% hierarchical-bootstrap interval of the paired gain lies above zero); \emph{\method{}}, the uniform rule (interval, permutation test and controls); and the acceptance rule of RRSI~\cite{xia2026rrsi}, adapted by us to paired data: a candidate is accepted when its mean per-case difference exceeds a noise tolerance measured by half-splitting the experiment's base repetitions (median \FWRRSIDeltaMed{} points). \emph{Best of $k$:} for $k$ of \FWKList{} we resample an incumbent and $k$ candidates from each experiment's base arm, select the best candidate by mean score and apply each rule to it. Control cases are resampled from the base arm in the same way, so the \method{} column also applies its control check. \emph{Split-half A/A:} each target case's base repetitions are shuffled and split into two halves of equal size (one repetition is left out when their number is odd), and the second half is compared with the first. Here the \method{} column requires the interval and permutation test only, because the comparison contains no controls. \emph{Acceptance of reported gains:} for the \FSRetestN{} reported gains with raw data, Table~\ref{tab:falsewin-power} reports acceptance under keep-the-best, interval plus controls, adapted RRSI, and the full \method{} rule. Appendix~\ref{app:eval} gives the procedure in full. The resampling treats repetitions of a case on one arm as exchangeable, ignores drift between runs made hours apart, and draws candidates independently, whereas real candidates are correlated. Whatever the dependence, the \method{} rate for $k$ candidates is at most $k$ times its single-candidate rate (a union bound on the underlying probabilities; the point estimates at $k=4$ and $k=8$ exceed $k$ times the $k=1$ estimate, but not $k$ times the upper end of its 95\% interval in Table~\ref{tab:falsewin}); the $k=1$ comparison is unaffected by dependence among candidates.

\subsection{Public Benchmark}\label{sec:design-public}
Outside the product platform, we ran the registered search and final comparison with a bare Claude agent (Claude Opus~5.5 in the Claude Code CLI, no domain tools), on all scorable tasks of AnalogCoder~\cite{lai2025analogcoder}; Sec.~\ref{sec:results-public} gives setup and result.

\subsection{Research Questions}
\textbf{RQ1 (Improvement and controls).} Do package changes improve the cases that revealed the failure, and do negative controls hold? Evidence: reported verdicts, pooled suite results by case class and the uniform re-test.

\textbf{RQ2 (False wins).} Does the dispose rule prevent false wins compared with keeping the best candidate, and how does it compare with a noise-band rule (RRSI~\cite{xia2026rrsi})? Evidence: the false-win resampling study and the movements of the evaluation set's controls.

\textbf{RQ3 (Adherence).} How often are changes rejected, amended or re-run? Evidence: outcomes of changes, registration timing, amendments and checker defects.

\textbf{RQ4 (Public benchmark).} What does the method do on a public benchmark where a strong bare agent's failures concentrate in a few tasks? Evidence: the AnalogCoder run.

Apart from the AnalogCoder protocol of RQ4, which was pre-registered, none of these questions was registered before the data existed; the analysis is descriptive, and no multiplicity correction is applied across suites.

\section{Results}\label{sec:results}

\subsection{RQ1: Improvement on Finding Cases, and Controls}
\label{sec:results-gains}

\paragraph{Reported verdicts.}
Table~\ref{tab:eval-verdicts} gives the verdicts as reported under each experiment's own registered rule: \FSVerdGain{} proven gain, \FSVerdNoChange{} no change (a no-regression rule that was met), \FSVerdNotProven{} not proven and \FSVerdFailed{} failed (a control moved, the change was worse, or a registered criterion was missed); \FSVerdUnclassified{} raw experiments carry no reported verdict. Among the \FSGainEffN{} reported gains whose effect is stated on the 0--1 score or pass-rate scale, the median effect is \FSGainMedAll{} points (interquartile range \FSGainQloAll{} to \FSGainQhiAll{}); recomputed from raw data on the gain cases it is \FSGainMedRaw{} points (\FSGainQloRaw{} to \FSGainQhiRaw{}). Appendix~\ref{app:eval} splits the verdicts by agent role, change type and scoring method.

\begin{table}[t]
\caption{Verdicts as reported by the experiments' authors. Raw: per-run data held and recomputed. Reported only: numbers taken from review text only. Last round: last included round of each change. Uniform accepts: raw experiments that the uniform rule accepts, of the raw experiments in the row.}
\label{tab:eval-verdicts}
\centering\scriptsize\setlength{\tabcolsep}{4pt}
\begin{tabular}{@{}lrrrrr@{}}
\toprule
Verdict as reported & All & Raw & \twoline{Reported}{only} & \twoline{Last}{round} & \twoline{Uniform}{accepts} \\
\midrule
Proven gain & 48 & 12 & 36 & 35 & 1 / 12 \\
No change & 23 & 4 & 19 & 20 & 0 / 4 \\
Not proven & 21 & 1 & 20 & 8 & 0 / 1 \\
Failed & 31 & 13 & 18 & 15 & 1 / 13 \\
Unclassified & 3 & 3 & 0 & 0 & 0 / 3 \\
\midrule
Total & 126 & 33 & 93 & 78 & 2 / 33 \\
\bottomrule
\end{tabular}
\end{table}

\begin{figure}[t]
\centering
\begin{tikzpicture}[font=\scriptsize,
  findbar/.style={rulePD, line width=1.1pt},
  ctlbar/.style={black!45, line width=0.8pt},
  findproven/.style={circle, fill=rulePD, draw=white, line width=0.5pt, inner sep=0pt, minimum size=5pt},
  findopen/.style={circle, fill=white, draw=rulePD, line width=0.9pt, inner sep=0pt, minimum size=5pt},
  ctlproven/.style={rectangle, fill=black!55, draw=white, line width=0.5pt, inner sep=0pt, minimum size=4pt},
  ctlopen/.style={rectangle, fill=white, draw=black!55, line width=0.8pt, inner sep=0pt, minimum size=4pt}]
\begin{axis}[
  width=0.62\columnwidth, height=4.6cm,
  xmin=-100, xmax=100, ymin=0.4, ymax=6.6,
  xtick={-100,-50,0,50,100}, xticklabels={$-100$,$-50$,0,$+50$,$+100$},
  xlabel={paired change in mean score (points), 95\% interval},
  ytick={1,2,3,4,5,6}, yticklabels={physical-design (0),circuit design (5),cross-agent changes (3),packaging (1),layout (4),general assistant (1)},
  y tick label style={font=\scriptsize}, ytick style={draw=none},
  axis x line*=bottom, axis y line*=left, y axis line style={draw=none}, tick style={black!50}, axis line style={black!50},
  xmajorgrids, grid style={black!8}, clip=false]
\draw[black!45, densely dashed] (axis cs:0,0.4) -- (axis cs:0,6.6);
\draw[ctlbar] (axis cs:-100,0.8) -- (axis cs:0,0.8);
\node[ctlopen] at (axis cs:-50,0.8) {};
\draw[findbar] (axis cs:-34,2.2) -- (axis cs:0,2.2);
\node[findopen] at (axis cs:-13,2.2) {};
\draw[ctlbar] (axis cs:-1,1.8) -- (axis cs:2,1.8);
\node[ctlopen] at (axis cs:0.4,1.8) {};
\draw[findbar] (axis cs:0,3.2) -- (axis cs:49,3.2);
\node[findopen] at (axis cs:17,3.2) {};
\draw[ctlbar] (axis cs:-7,2.8) -- (axis cs:8,2.8);
\node[ctlopen] at (axis cs:-0.3,2.8) {};
\draw[findbar] (axis cs:11,4.2) -- (axis cs:46,4.2);
\node[findopen] at (axis cs:28,4.2) {};
\draw[ctlbar] (axis cs:0.4,3.8) -- (axis cs:15,3.8);
\node[ctlopen] at (axis cs:7,3.8) {};
\draw[findbar] (axis cs:11,5.2) -- (axis cs:63,5.2);
\node[findproven] at (axis cs:34,5.2) {};
\draw[ctlbar] (axis cs:0.4,4.8) -- (axis cs:26,4.8);
\node[ctlproven] at (axis cs:11,4.8) {};
\draw[findbar] (axis cs:16,6.2) -- (axis cs:77,6.2);
\node[findopen] at (axis cs:50,6.2) {};
\draw[ctlbar] (axis cs:-4,5.8) -- (axis cs:7,5.8);
\node[ctlopen] at (axis cs:1,5.8) {};
\node[findproven] at (axis cs:-96,7.75) {}; \node[anchor=west, inner sep=1pt] at (axis cs:-92,7.75) {finding cases};
\node[ctlproven] at (axis cs:12,7.75) {}; \node[anchor=west, inner sep=1pt] at (axis cs:16,7.75) {controls};
\node[findproven] at (axis cs:-96,7.15) {}; \node[findopen] at (axis cs:-88,7.15) {}; \node[anchor=west, inner sep=1pt, text=black!60] at (axis cs:-84,7.15) {filled: proven; open: not proven};
\end{axis}
\end{tikzpicture}
\caption{Paired gains by suite and case class. Each row is one suite of the evaluation set, ordered by the gain on its finding cases (the number of distinct finding cases is in parentheses; physical design has none and sits at the bottom). Blue: the paired gain on finding cases, which each change was written for (in-sample). Grey: the gain on negative controls, cases not used to write the change. Marks are means and bars 95\% hierarchical-bootstrap intervals; a filled mark is a proven gain (interval above zero and permutation $p<0.025$). A proven gain on finding cases appears in \FSSuitesProvenFinding{} suite, layout. General assistant and packaging have intervals above zero but rest on one finding case each, too few pairs for the permutation test to reach $p<0.025$. No control interval lies entirely below zero: those of layout and packaging lie just above it (lower ends \OLCtlLoLayout{} and \OLCtlLoPackaging{}), and that of the single physical-design control, which fell in \OLCtlPhysDiffering{} of its \OLCtlPhysPairs{} pairs, ends at zero (\OLCtlPhysCI{}). Data: Table~\ref{tab:eval-suites}.}
\label{fig:suites}
\end{figure}
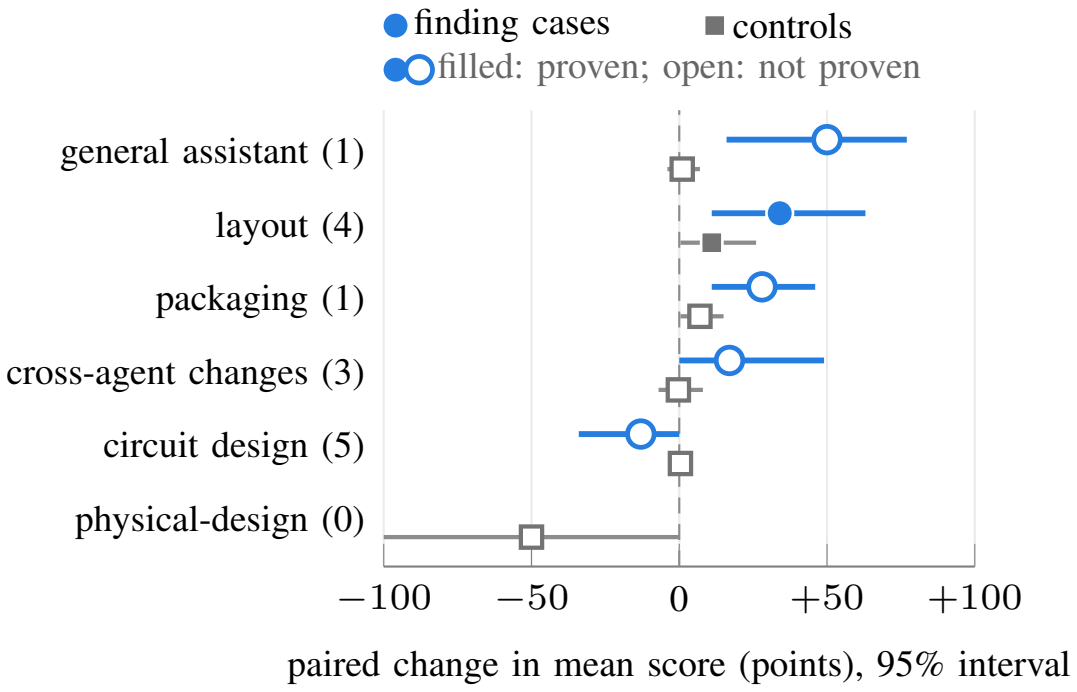

\paragraph{Gains by suite and case class.}
Table~\ref{tab:eval-suites} gives the pooled results and Fig.~\ref{fig:suites} plots them. On finding cases, a proven gain under the uniform rule appears in \FSSuitesProvenFinding{} of \FSSuites{} suites: \OLProvenFindingDetail{}. The other \FSSuitesNotProvenFinding{} show no proven gain: the physical-design suite has no finding cases in its last included round, and \OLSuitesNotProvenWithCases{} are not proven, circuit design among them, whose finding cases fell by \OLCircuitDrop{} points (95\% CI \OLCircuitCI{}; one-sided $p=\OLCircuitPLoss{}$ for a loss, so not a proven loss). With each change as the unit instead (a bootstrap and an exact one-sided sign-flip test over the changes of a suite, computed from each experiment's gain in points, on its finding cases or, where it marks none, on all its non-control cases), the number of proven suites is \FSSuitesProvenChange{}: layout's mean gain is \OLChgMean{} points over the \OLChgN{} of its \OLChgSuiteChanges{} changes whose last round has non-control cases (95\% CI \OLChgCI{}, $p=\OLChgP{}$). With \OLChgN{} changes the exact test cannot reach $p<0.025$ whatever the effect (its smallest attainable $p$ is $2^{-n}$ for $n$ changes, here $\OLChgMinP{}$), so the pooled layout result is evidence about the observed cases, not about further changes. Two other suites, \OLCIOnlyDetail{}, have intervals above zero on finding cases but are not starred: each rests on a single finding case with \OLCIOnlyPairs{} pairs respectively, all favouring the change, and an exact paired permutation test on $k$ such pairs cannot go below $p=1/2^{k}$ (here \OLCIOnlyP{}), so neither can reach $p<0.025$. On pre-existing cases \FSSuitesProvenPreexisting{} suites show a proven change in either direction; the class holds only \FSPreexistingCases{} distinct cases, and \FSSuitesWithoutPreexisting{} suites have none. On controls no suite shows a proven loss. \FSSuitesProvenControl{} suite reads as a proven gain on its controls, \FSSuitesProvenControlDetail{}. This move is upward, not a regression, though the method's two-sided control test (Sec.~\ref{sec:dispose}) would read it as MOVED. In the pooled rows (last included raw round of each change) \FSSuiteCtlDown{} of \FSSuiteCtlTotal{} control clusters fell by more than \FSNullThreshold{} points: the single control of the physical-design suite.

\begin{table*}[t]
\caption{Pooled result per suite and case class, last included raw round of each change within the suite. $n$: distinct cases. Base$\to$chg.: mean score of the base and the changed package. $\Delta$: paired difference in percentage points with a 95\% hierarchical-bootstrap interval; $^{\ast}$ marks a proven gain under the uniform rule (interval above zero and permutation $p<0.025$). Finding cases are in-sample. Controls moved: control clusters whose mean fell by more than \FSNullThreshold{} points, of all control clusters, in the pooled rounds.}
\label{tab:eval-suites}
\centering\scriptsize\setlength{\tabcolsep}{4pt}
\begin{tabular}{@{}lrrclrclrclc@{}}
\toprule
 & & \multicolumn{3}{c}{(a) Finding cases, in-sample} & \multicolumn{3}{c}{(b) Negative controls} & \multicolumn{3}{c}{(c) Pre-existing cases} & \\
\cmidrule(lr){3-5}\cmidrule(lr){6-8}\cmidrule(lr){9-11}
Suite & Changes & $n$ & Base$\to$chg. & $\Delta$ [95\% CI] & $n$ & Base$\to$chg. & $\Delta$ [95\% CI] & $n$ & Base$\to$chg. & $\Delta$ [95\% CI] & \twoline{Controls}{moved} \\
\midrule
circuit design & 6 & 5 & 91\%$\to$78\% & $-13$ [$-34$, $+0$] & 3 & 98\%$\to$99\% & $+0$ [$-1$, $+2$] & 0 & -- & -- & 0 / 4 \\
general assistant & 2 & 1 & 28\%$\to$78\% & $+50$ [$+16$, $+77$] & 3 & 84\%$\to$85\% & $+1$ [$-4$, $+7$] & 4 & 73\%$\to$69\% & $-5$ [$-16$, $+4$] & 0 / 3 \\
layout & 6 & 4 & 50\%$\to$84\% & $+34$ [$+11$, $+63$]$^{\ast}$ & 11 & 80\%$\to$91\% & $+11$ [$+0.4$, $+26$]$^{\ast}$ & 2 & 90\%$\to$90\% & $+0$ [$-7$, $+9$] & 0 / 11 \\
cross-agent changes & 4 & 3 & 0\%$\to$17\% & $+17$ [$+0$, $+49$] & 5 & 75\%$\to$75\% & $+0$ [$-7$, $+8$] & 12 & 74\%$\to$74\% & $+1$ [$-4$, $+6$] & 0 / 5 \\
packaging & 2 & 1 & 71\%$\to$98\% & $+28$ [$+11$, $+46$] & 3 & 79\%$\to$86\% & $+7$ [$+0.4$, $+15$] & 0 & -- & -- & 0 / 3 \\
physical-design & 1 & 0 & -- & -- & 1 & 100\%$\to$50\% & $-50$ [$-100$, $+0$] & 0 & -- & -- & 1 / 1 \\
\bottomrule
\end{tabular}
\end{table*}

\paragraph{Uniform re-test of individual experiments.}
\FSRetestN{} of the \FSVerdGain{} reported gains have raw data. The uniform rule accepts \FSRetestConfirmed{} of them and reads the other \FSRetestUnconfirmed{} as not proven; no experiment reads as a proven loss (Table~\ref{tab:eval-retest}). The main reason is sample size under the pair-level sign-flip test, not effect size: in \FWPowerLtSix{} of the \FSRetestN{} the gain rests on fewer than six differing pairs, and an exact sign-flip test on fewer than six differing pairs cannot reach $p<0.025$ whatever the effect. \FSRawLeTwoFinding{} of the \FSRaw{} raw experiments have at most two finding cases, and \FSRepsLeThree{} of all \FSIncluded{} used three repetitions or fewer. The re-test shows that the registered rules were less strict than the uniform rule, not that the unconfirmed gains are false; the pooled rows use more observations.

\paragraph{Controls in individual experiments.}
A control moved in \FSCtlMoved{} experiments. Those rounds were reported as failed in \FSCtlMovedFailed{} cases, not proven in \FSCtlMovedNotProven{}, no change in \FSCtlMovedNoChange{} and a proven gain in \FSCtlMovedGain{}; for \FSCtlMovedLanded{} of those \FSCtlMoved{} rounds the associated change landed, \FSCtlMovedLandedLater{} of them after a further included round of the same change.

\subsection{RQ2: False Wins}
\label{sec:results-falsewin}

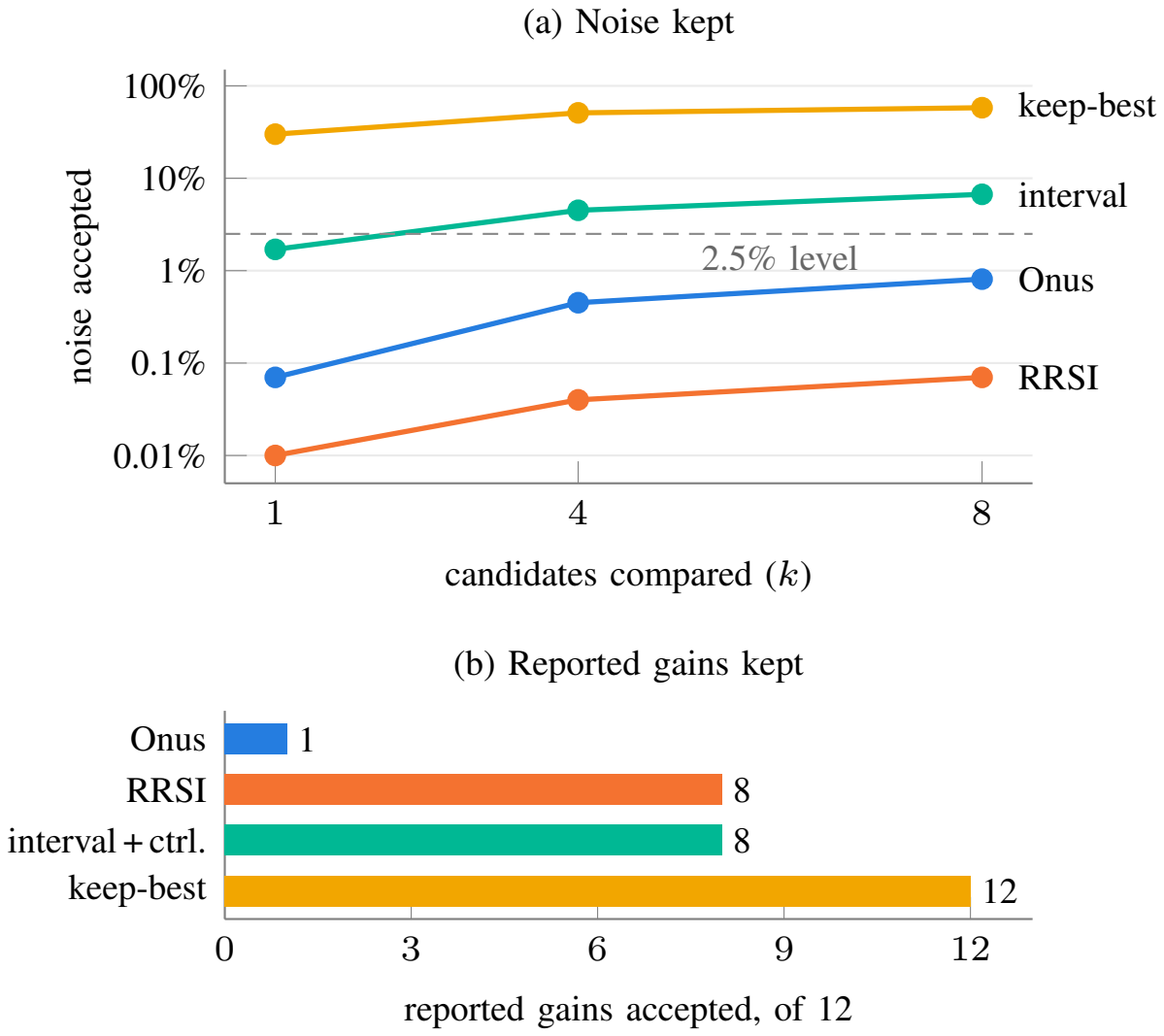
\begin{figure}[t]
\centering
\begin{tikzpicture}[font=\scriptsize]
\begin{axis}[
  name=noise, width=0.80\columnwidth, height=4.4cm,
  ymode=log, ymin=0.005, ymax=150, xmin=0.5, xmax=8.5,
  xtick={1,4,8}, xlabel={candidates compared ($k$)},
  ytick={0.01,0.1,1,10,100}, yticklabels={0.01\%,0.1\%,1\%,10\%,100\%}, yminorticks=false,
  ylabel={noise accepted}, ylabel style={yshift=-4pt},
  axis x line*=bottom, axis y line*=left, tick style={black!50}, axis line style={black!50},
  ymajorgrids, grid style={black!8},
  title={(a) Noise kept}, title style={yshift=-4pt},
  every axis plot/.append style={line width=1pt, mark size=1.6pt},
  clip=false]
\addplot[ruleNaive, mark=*] coordinates {(1,30) (4,51) (8,58)};
\addplot[ruleCI, mark=*] coordinates {(1,1.7) (4,4.5) (8,6.7)};
\addplot[ruleRRSI, mark=*] coordinates {(1,0.01) (4,0.04) (8,0.07)};
\addplot[rulePD, mark=*] coordinates {(1,0.07) (4,0.45) (8,0.81)};
\draw[black!45, densely dashed] (axis cs:0.5,2.5) -- (axis cs:8.5,2.5);
\node[anchor=north, black!60, inner sep=2pt] at (axis cs:6,2.5) {2.5\% level};
\node[anchor=west, inner sep=1pt] at (axis cs:8.3,58) {keep-best};
\node[anchor=west, inner sep=1pt] at (axis cs:8.3,6.7) {interval};
\node[anchor=west, inner sep=1pt] at (axis cs:8.3,0.81) {\method{}};
\node[anchor=west, inner sep=1pt] at (axis cs:8.3,0.07) {RRSI};
\end{axis}
\begin{axis}[
  at={(noise.south west)}, anchor=north west, yshift=-1.55cm,
  width=0.80\columnwidth, height=3.0cm,
  xmin=0, xmax=13, xtick={0,3,6,9,12},
  xlabel={reported gains accepted, of \FWPowerN{}},
  ytick={1,2,3,4}, yticklabels={\method{},RRSI,{interval\,+\,ctrl.},keep-best},
  ymin=0.45, ymax=4.55, y dir=reverse,
  axis x line*=bottom, axis y line*=left, tick style={black!50}, axis line style={black!50},
    title={(b) Reported gains kept}, title style={yshift=-4pt}, clip=false]
\fill[rulePD] (axis cs:0,0.7) rectangle (axis cs:1,1.3);
\node[anchor=west, inner sep=2pt] at (axis cs:1,1) {1};
\fill[ruleRRSI] (axis cs:0,1.7) rectangle (axis cs:8,2.3);
\node[anchor=west, inner sep=2pt] at (axis cs:8,2) {8};
\fill[ruleCI] (axis cs:0,2.7) rectangle (axis cs:8,3.3);
\node[anchor=west, inner sep=2pt] at (axis cs:8,3) {8};
\fill[ruleNaive] (axis cs:0,3.7) rectangle (axis cs:12,4.3);
\node[anchor=west, inner sep=2pt] at (axis cs:12,4) {12};
\end{axis}
\end{tikzpicture}
\caption{How often each acceptance rule keeps noise, and how many reported gains it keeps. The four rules are keeping the best-scoring candidate, a bootstrap interval alone, RRSI's noise tolerance adapted to paired data, and \method{}. (a)~Share of null searches in which each rule accepts pure noise, when the best of $k$ candidates resampled from the base arm is compared with the incumbent (Table~\ref{tab:falsewin}; log scale). Keeping the best-scoring candidate accepts noise in \FWNaiveKOne{} to \FWNaiveKEight{} of searches; our rule accepts it in \FWPDKOne{} to \FWPDKEight{}, below the 2.5\% one-sided level at every $k$. (b)~The same rules, with the interval rule now also checking controls, applied to the \FWPowerN{} gains that experiments reported with raw data. At these sample sizes our rule keeps \FWPowerPD{} of them. RRSI's tolerance keeps even less noise in (a) and \FWRRSIPower{} gains in (b). Our rule's lower retention comes from its exact permutation test, which cannot reach $p<0.025$ on fewer than six differing pairs.}
\label{fig:falsewin}
\end{figure}

Table~\ref{tab:falsewin} gives the false-win rates and Fig.~\ref{fig:falsewin} plots them against the number of candidates. With a single noise candidate the naive rule keeps it in \FWNaiveKOne{} of resampled searches; best of four raises it to \FWNaiveKFour{}, and the best of eight to \FWNaiveKEight{}. The interval alone cuts the rate to \FWCIOnlyKOne{}, \FWCIOnlyKFour{} and \FWCIOnlyKEight{}. The \method{} rule accepts noise in \FWPDKOne{}, \FWPDKFour{} and \FWPDKEight{}. Its rate also grows with $k$, because the rule is applied to the candidate that scored best on the same sample, and the method makes no correction for the number of candidates (Sec.~\ref{sec:dispose}); in these data it stays below its nominal one-sided level at every $k$ tested. In the split-half test the second half looks better than the first in \FWSplitNaive{} of comparisons; the interval alone accepts \FWSplitCIOnly{}, and the interval plus permutation test on target cases accepts \FWSplitPD{} (95\% interval \FWSplitPDLo{} to \FWSplitPDHi{}). The interval-only figures matter beyond this study: at half these sample sizes (split-half) or after choosing the best of several candidates, a bootstrap lower bound above zero, one of the registered gain criteria here, is not conservative on its own; hence the method also requires the permutation test.

\begin{table}[t]
\caption{False-win rate on null comparisons resampled from the recorded base-arm runs of \FWExperiments{} experiments of the evaluation set (no synthetic outcomes), at each experiment's own sample size (split-half: half its base repetitions per side). RRSI tolerance: RRSI's rule~\cite{xia2026rrsi} adapted to paired data (Sec.~\ref{sec:design-falsewin}). Best-of-$k$ ranges are 95\% intervals over experiments. Split-half Wilson intervals summarize the pooled splits, conditional on the experiments observed.}
\label{tab:falsewin}
\centering\scriptsize\setlength{\tabcolsep}{3pt}
\resizebox{\columnwidth}{!}{%
\begin{tabular}{@{}lllll@{}}
\toprule
Null comparison & Naive keep-the-best & CI only & RRSI tolerance & \method{} \\
\midrule
Best of $k=1$ noise candidates & 30\% (23\% to 37\%) & 1.7\% & 0.01\% (0.00\% to 0.03\%) & 0.07\% (0.01\% to 0.13\%) \\
Best of $k=4$ noise candidates & 51\% (39\% to 63\%) & 4.5\% & 0.04\% (0.00\% to 0.13\%) & 0.45\% (0.15\% to 0.81\%) \\
Best of $k=8$ noise candidates & 58\% (43\% to 71\%) & 6.7\% & 0.07\% (0.00\% to 0.23\%) & 0.81\% (0.32\% to 1.4\%) \\
\midrule
Split-half A/A (base arm only) & 30\% & 12\% & 0.20\% (0.09\% to 0.44\%) & 0.20\% (0.09\% to 0.44\%)$^{\dagger}$ \\
\bottomrule
\end{tabular}%
}
\par\smallskip\raggedright $^{\dagger}$Split-half uses target cases only. The \method{} entry requires the interval and permutation test, with no control check.
\end{table}

\paragraph{Acceptance of reported gains.}
Applied to the \FWPowerN{} reported gains with raw data, the naive rule accepts \FWPowerNaive{}, the interval with controls \FWPowerCICtl{} and the full \method{} rule \FWPowerPD{} (Table~\ref{tab:falsewin-power}, Appendix~\ref{app:eval}). At these sample sizes most reported gains, including large ones, do not clear the permutation threshold. Because the true effects are unknown, these counts measure retention of reported gains rather than statistical power against a known alternative.

\paragraph{RRSI's noise tolerance.}
Adapted to these data (Sec.~\ref{sec:design-falsewin}), the acceptance rule of RRSI~\cite{xia2026rrsi} accepts noise in \FWRRSIKOne{}, \FWRRSIKFour{} and \FWRRSIKEight{} of best-of-$k$ resampled searches: it beats keep-the-best by two to three orders of magnitude (\FWRRSIKEight{} against \FWNaiveKEight{} at $k=8$), while \method{} beats keep-the-best by about two (\FWPDKEight{}); it is below the \method{} rule at every $k$; and it accepts noise in \FWSplitRRSI{} of split-half comparisons, the kind of null its tolerance is read from, the same rate as \method{} (\FWSplitPD{}). On the real data it accepts \FWRRSIPower{} of the \FWPowerN{} reported gains, against \FWPowerPD{} for \method{} (Table~\ref{tab:falsewin-power}). At these sample sizes a base-arm tolerance keeps less noise in the best-of-$k$ nulls, the same in the split-half null, and retains more reported gains than our rule. The main reason is the exact permutation test, which cannot reach $p<0.025$ when fewer than six pairs differ, as in \FWPowerLtSix{} of the \FWPowerN{}. The tolerance has costs of its own: it has no control check, so it can accept a change that breaks nearby behaviour; it is zero where every base repetition agrees (\FWRRSIDeltaZero{} of \FWExperiments{} experiments), so there any gain is accepted; and it rests on the same exchangeable-repetition assumption as our resampling study. This compares two acceptance rules on our data, not RRSI's search; the adaptation is ours.

\paragraph{Control movements.}
The raw data hold \FSNullComparisons{} control comparisons in \FSNullExperiments{} experiments: \FSNullDown{} fell by more than \FSNullThreshold{} points (\FSNullDownRate{}, 95\% interval \FSNullDownRateLo{} to \FSNullDownRateHi{}), \FSNullUp{} rose by more than \FSNullThreshold{} points, and \FSNullProven{} read as a proven gain or loss on their own under the uniform test.

\subsection{RQ3: Adherence to the Protocol}
\label{sec:results-cost}

\paragraph{Outcomes and repeated rounds.}
Of the \FSChanges{} changes, \FSLanded{} landed, \FSParked{} were closed without merging and \FSOpen{} remained open. \FSMultiRound{} changes have more than one included round (up to \FSMaxRounds{}): \the\numexpr\FSVerdFailed-\FSLastFailed\relax{} of the \FSVerdFailed{} failed rounds were not the last included round of their change. Taking only the last round of each change, \FSLastGain{} were reported as a proven gain, \FSLastNoChange{} as no change, \FSLastNotProven{} as not proven and \FSLastFailed{} as failed. A sequence of rounds that ends when one passes is a sequence of tests with no correction for the number of tries.

\paragraph{Registration, amendments and defects.}
A registration earlier than the run start can be shown for only \FSPreregBefore{} of the \FSIncluded{} experiments. \FSAmendExperiments{} experiments record at least one amendment, \FSCheckerBugExperiments{} report a checker or scorer defect, and runs their authors declared void are excluded. Appendix~\ref{app:eval} gives the full audit.

The team ran repeated rounds and recorded rejections (\FSVerdFailed{} experiments reported as failed), but followed the protocol loosely (rules amended, rounds repeated, judge calibration stated for only \FSJudgeCalibrated{} of the \FSJudgeScored{} jury-scored experiments), which is why we re-analyse under one rule.

\subsection{RQ4: A Public Benchmark (AnalogCoder)}
\label{sec:results-public}

We ran the registered benchmark protocol with a bare agent on all scorable tasks of AnalogCoder, where the agent's failures concentrate in a few tasks. The method accepted neither proposal, and the final comparison of two identical harnesses reads as not proven.

\paragraph{Setup.}
We apply \method{} to a bare Claude agent (Claude Opus~5.5, model ID \texttt{claude-opus-5-5}, high effort, the
Claude Code CLI 2.1.280, in a Linux sandbox with ngspice and PySpice, no domain tool library) on AnalogCoder~\cite{lai2025analogcoder}. The jury seats were
\texttt{claude-opus-5-5}, \texttt{gpt-6-sol} and \texttt{kimi-k3}, and the fixer \texttt{claude-opus-5-5}, all at high effort.
Of its 24 tasks, two are excluded upstream and three fail the benchmark's own grader with the
reference solution in our environment, leaving 19 scorable tasks.
The protocol was pre-registered (document hash pinned in the configuration and checked at launch). Scoring is \emph{full-benchmark and in-sample} (as in MILO's reported scores~\cite{jana2026milo}, but without the held-out validation split that MILO also keeps): tasks with at least one failure in a prior screening of the starting harness $H_0$
(the \emph{headroom} tasks) form both the search set and the check set, and the final comparison scores all 19 tasks. The three protected tasks (p1, p5 and p15) were selected from the always-passing tasks by taking the tasks with the most prior runs, with ties broken by a seeded shuffle. The benchmark jury classified failures from stripped transcripts without grader evidence. This protocol used the original tasks and omitted separate judge calibration, variant generation, A/A checks during search and sham-harm checks.
\method{} ran up to two rounds with one candidate change per round. A change was accepted only if, in a
paired evaluation against the incumbent on the headroom and protected tasks (5 runs per arm), the
one-sided hierarchical-bootstrap lower bound of the gain was above zero, a paired sign-flip
permutation test gave $p<0.05$, and no protected task fell by more than one run in five.
The final comparison runs $H_0$ and the \method{} harness $H_{\mathrm{\method}}$ on all 19 tasks, 5 fresh runs
per arm (190 runs), reporting a 95\% hierarchical-bootstrap interval and a permutation test;
we call a result a \emph{proven gain} only if the interval lies above zero and $p<0.025$.

\paragraph{Search.}
In each round (Table~\ref{tab:analogcoder-rounds}), two of the three judges
(Claude Opus~5.5 and GPT-6 Sol; the third seat, Kimi~K3, returned no parseable reply) agreed on the same failure class: the agent
checked a single DC operating point without sweeping it. In the second round the jury also identified an interface mismatch; the candidate again targeted verification. Round~1 added a
self-verification instruction to the system prompt; round~2 made it a mandatory, numbered first
step. Neither change met the acceptance rule: in round~2 the agent followed the change in
35 of 35 runs (2 of 35 for the incumbent), yet its headroom-task pass rate did not rise.

\begin{table}[t]
\caption{\method{} search on AnalogCoder (bare Claude). A: incumbent, B: candidate; 4 headroom tasks $\times$ 5 runs per arm; followed-change counts are over all 7 A/B tasks (4 headroom and 3 protected) $\times$ 5 runs, 35 per arm. $^\dagger$The round-1 pattern missed PySpice sweeps, so the followed-change counts are uninformative.}
\label{tab:analogcoder-rounds}
\centering\scriptsize\setlength{\tabcolsep}{2pt}
\begin{tabular}{@{}clccc@{}}
\toprule
Rd & Change to the harness & Followed B / A & Passes A$\to$B & Kept \\
\midrule
1 & Verify with DC/AC/tran sweeps & ---$^\dagger$ & 3/20$\to$5/20 & no \\
2 & Same, as mandatory first step & 35/35 / 2/35 & 7/20$\to$5/20 & no \\
\bottomrule
\end{tabular}
\end{table}

\paragraph{Result.}
Because no change was accepted, $H_{\mathrm{\method}}=H_0$ and the final measures run-to-run variation
between identical harnesses (Table~\ref{tab:analogcoder-final}): 78.9\% vs.\ 82.1\%,
$+3.2$ points, 95\% CI $[-3.2, 10.5]$, $p=0.27$, \emph{not proven}. Tasks p8 and p12 failed in every
run of both arms, and p9 passed once in each arm. For reference, the AnalogCoder paper reports
pass@1 of 66.1\% for GPT-4o with its circuit tool library and 54.2\% without, on all 24 tasks
with a different system; these numbers are context, not a paired comparison.

\begin{table}[t]
\caption{Final comparison on AnalogCoder, bare Claude, 5 runs per task per arm. No change was accepted, so both arms run the same harness. Four tasks without a prior screening record count in the headline only.}
\label{tab:analogcoder-final}
\centering\scriptsize\setlength{\tabcolsep}{2pt}
\begin{tabular}{@{}lccccc@{}}
\toprule
Tasks & $n$ & $H_0$ & $H_{\mathrm{\method}}$ & $\Delta$ pts [95\% CI] & Reading \\
\midrule
All (headline) & 19 & 78.9\% & 82.1\% & $+3.2$ [$-3.2$, $10.5$] & not proven \\
Headroom & 4 & 20.0\% & 25.0\% & $+5.0$ [$-15.0$, $30.0$] & not proven \\
Always-pass & 11 & 94.5\% & 96.4\% & $+1.8$ [$-5.5$, $10.9$] & not proven \\
\bottomrule
\end{tabular}
\end{table}

\paragraph{Interpretation.}
Both candidate edits targeted the recurring verification failure. The round~2 change reached the agent's context and met the measured behaviour criterion in every candidate run. The change did not demonstrate a gain and was rejected. On these tasks, making sweep verification a mandatory first step did not raise the pass rate, although the agent followed it. Failures are concentrated: in a prior screen of one to three runs per task, four of the 15 screened tasks failed at least once, which limits the power of the headroom comparison. Four other scorable tasks lacked screening records.

\paragraph{Limitations.}
The headroom check set is small (4 tasks). The run resumed after infrastructure fixes under the same spending cap. The round-1 behaviour measure was blind to
PySpice sweeps, so its counts do not measure adherence in that round.
Results cover one benchmark and one model generation.

\section{Discussion and Limitations}\label{sec:discussion}

\textbf{What the evidence supports.} The proven layout gain shows that the pooled layout fixes improve the cases they were written for without a proven loss on nearby controls; with each change as the unit it cannot be proven at this sample size (\OLChgN{} changes; smallest attainable $p=\OLChgMinP{}$), so it is evidence about these cases, not about further changes. Whether accepted changes improve new work needs a held-out comparison, which we do not have. \method{} is closest to approximate policy iteration with an LLM-written improvement operator and a statistical acceptance filter, or, for readers who reserve ``RL'' for parametric gradients, reward-proposed, test-accepted policy iteration.

\textbf{Other acceptance rules, and room to improve.} On the same data, the concurrent acceptance rule of RRSI~\cite{xia2026rrsi}, adapted to paired data (a gain must exceed a noise band measured from repeated base runs) beats keep-the-best by two to three orders of magnitude (\FWRRSIKEight{} against \FWNaiveKEight{} of best-of-eight null searches, where our rule accepts \FWPDKEight{}), and it accepts more of the reported gains with raw data than our rule (\FWRRSIPower{} against \FWPowerPD{} of \FWPowerN{}; Sec.~\ref{sec:results-falsewin}).

\textbf{Reward hacking and self-grading.} On the platform the coordinating model plays the expert by default and shares a vendor with one of the three judges; a fix that makes the agent \emph{sound} better would raise $\Rjury$ without improving the work~\cite{gao2023scaling,manheim2018goodhart,panickssery2024self}. Partial mitigations, in order: a multi-vendor jury, a reviewed test, a paired evaluation with controls, arm-hidden judging, pre-registration, and deterministic checkers where they exist (\FSDetOnly{} experiments are scored by them alone). Multi-vendor LLM change review is a further partial safeguard: it can veto a fix that only makes the agent sound better, but its reviewers are LLMs too, and this evaluation does not estimate its effect on that risk. What remains: judges are LLMs and can share blind spots, and where a judge panel scores the paired evaluation, the measurement that disposes is made by the same kind of instrument that proposed, with judges from the jury's vendors; procedure (fixed criteria, calibrated judges, fresh paired runs, controls, a test no judge can override) separates the two roles, not an independent source of truth. The evaluation data cannot separate a real improvement from one that only sounds better to the judges; the false-win study measures only the noise part of the risk.

\textbf{Threats to validity}. Counts refer to the \FSIncluded{} included experiments (\FSRaw{} raw, \FSReportedOnly{} reported only) on \FSChanges{} changes.
\emph{Sample size:} \FSRepsLeThree{} experiments used at most three repetitions; of the raw ones, \FSRawLeTwoFinding{} have at most two finding cases, \FSRawLtSixPairs{} measure the gain on fewer than six pairs and \FSRawNoGainCase{} more have no gain case.
\emph{In-sample cases:} finding cases were written from the observed failure in \FSInsampleYes{} experiments, not in \FSInsampleNo{}, unstated in \FSInsampleUnknown{}; controls and pre-existing cases provide additional comparisons, but none of the platform experiments used a prospectively held-out set.
\emph{Judges:} panels scored \FSJudgeScored{} experiments. Of the \FSJudgeNoStatedCal{} without documented calibration, \FSJudgeCalNotNeeded{} used a deterministic checker to decide the outcome. Where a verdict depended on judge scores, undocumented calibration limits its interpretation.
\emph{Amendments and repeated rounds:} \FSAmendExperiments{} experiments record amendments and \FSMultiRound{} changes ran more than once (Sec.~\ref{sec:results-cost}), uncorrected; runs were voided by the change's own team, sometimes after seeing results.
\emph{Pre-registration timing:} shown to predate the run for \FSPreregBefore{} experiments only (a timestamp does not rule out later edits).
\emph{Controls:} \FSCtlWithout{} experiments ran none, and \FSCtlMovedGain{} was reported as a proven gain although a control moved.
\emph{Checker defects:} \FSCheckerBugExperiments{} experiments report one; fixing a checker after seeing results is an amendment.
\emph{Scope:} one organisation and product, chip design only; the agent model is recorded for \FSModelRecorded{} experiments (Sec.~\ref{sec:design-data}); \FSRanLocal{} experiments ran locally, \FSRanCloud{} on cloud machines, \FSRanUnknown{} unknown (not controlled); platform, cases and fixtures are not public.
\emph{Dataset construction:} LLM agents extracted the records from review text; the verdict class was wrong in \VerVerdictClassErrors{} of \VerSample{} hand-checked experiments (about one in \VerVerdictResidualOneIn{} in this sample), keyword search misses unmentioned or deleted runs, and \FSTwoInputForms{} experiments compare two input forms (flagged, included).
\emph{False-win resampling study:} nulls resample recorded base runs (exchangeable, no drift, independent candidates, same-sample selection, coarse intervals at two to six repetitions); the RRSI arm adapts an aggregate-score rule (one half-split tolerance per experiment, no cost, novelty or leakage terms).
\emph{Public benchmark:} one benchmark and model generation, scored in-sample, four-task check set (Sec.~\ref{sec:results-public}).
\emph{Not evaluated:} the jury's validity as a reward, inter-judge agreement and the benefit of cross-vendor composition, how often expert steering intervened and whether it changed outcomes, human review time, the A/A and sham-harm checks (in the code, one end-to-end check) and sensitivity to the agent model and reasoning effort.




\section{Conclusion}
We presented \method{}, a training-free method for tool-using agents whose work has no verifiable answer. The policy is the agent's versioned package over a frozen model. A multi-vendor jury reads the agent's runs and its critique becomes a general, tested change, but the jury only proposes: a failing-then-passing test and a pre-registered paired evaluation with negative controls decide what stays. On \FSIncluded{} paired evaluations from a chip design platform, re-analysed under one rule where raw data exist, package changes show a proven in-sample gain in \FSSuitesProvenFinding{} of \FSSuites{} suites (layout, \OLProvenFindingMin{} points) and in \FSSuitesProvenChangeWord{} when each change is the unit, with no proven loss on controls. In a resampling study of the recorded runs the dispose rule accepts noise far less often than keeping the best-scoring candidate, while retaining \FWPowerPD{} of \FWPowerN{} reported gains in these small experiments. On a public benchmark, AnalogCoder, where the agent's failures concentrate in a few tasks, neither proposed change met the acceptance rule, so the starting harness was kept. Future work: a prospective campaign with held-out cases and calibrated judges; matched jury-only campaigns; sequential, anytime-valid designs of the paired evaluation~\cite{howard2021timeuniform} that keep error control across rounds and amended registrations; per-change planning of cases and repetitions so that the exact test can reject (at least six differing pairs); and measured judge independence.

\paragraph{Code availability.} The implementation, the AnalogCoder run records and the scripts that compute every number in this paper are in the Onus repository (\url{https://github.com/AIDAChip-Inc/Onus}) at revision \texttt{a1965f8}; the AnalogCoder numbers can be regenerated from the released records. The field-study run data are internal to the platform and are not released, so the field-study numbers can be regenerated only with those data.

\FloatBarrier
\bibliographystyle{IEEEtran}
\bibliography{refs}

\appendices

\section{A Worked Example}\label{app:example}

This appendix follows the experiment drawn in Fig.~\ref{fig:loop} from finding to decision; the paired outcomes come from the run reports and the acceptance margin from the registration.

\textbf{Finding.} Two agents that use the same write guard treated a notice they had printed themselves as approval for a guarded write, while a turn that had already been approved still stopped at a minor plan check. Expected: a guarded write waits for an approval on record, and an approved turn goes on. Root cause: the guard read text written by the model as an approval.

\textbf{Change and test.} One change to the guard: only an approval on record unlocks a guarded write, a refusal no longer names a line the agent could print to unlock it, and an approved turn passes the non-critical plan checks without waiting. Its tests pin three behaviours: a printed notice never counts as approval, an approved turn passes a non-critical check at once, and even in an approved turn a critical check still needs its own approval.

\textbf{Cases and controls.} Two finding cases, one per agent, were written after the failure was seen; the base package failed every repetition of both (fail-first). The two negative controls were cases the base package passed every time: an unattended, already-approved run that must still finish, and a routine documentation task.

\textbf{Registered criteria.} A deterministic check per case decides (a run passes if every check passes) and judge scores are reported only. The change is accepted if, pooled over the two finding cases, it passes at least \OLExOwnMargin{} more runs than the base package and both controls hold.

\textbf{An earlier round.} The first round of this change staged \OLExRoneFinding{} finding cases, these two and a third. On the same panel-score outcomes its finding cases read as a proven gain (\OLExRoneDelta{} points, 95\% CI \OLExRoneCI{}, $p=\OLExRoneP{}$), but the unattended control fell from \OLExRoneCtlBase{} to \OLExRoneCtlChg{} passes: with that version, an approved unattended run could pass the guard only by printing a line the agent never prints. Both rules rejected it and it went back to the propose step. After the fix, the one retest the registration allowed ran the changed package on the two cases and the controls and reused the first round's base-arm runs, an amendment the dataset records.

\textbf{Decision.} Table~\ref{tab:example} gives every pair of the retest, \OLExReps{} repetitions per arm. Under its own rule the change was accepted: the change review records that the registered checks passed and both controls held. The run reports print each run's panel score, and Table~\ref{tab:example} counts a run as a pass at a panel score of at least 0.6. On these panel-score outcomes the change passed \OLExOwnChg{} pooled runs on the finding cases against \OLExOwnBase{} for the base package, and under the uniform rule (Sec.~\ref{sec:design-uniform}) the paired delta on the finding cases reads as a proven gain and no control moved down: accepted. Its per-run outcomes come from run reports committed with the change, not from a run folder or the change review, so the evaluation set counts it as reported only. The $p$-value treats repetition pairs within a case as separately exchangeable, and two finding cases say little about other cases.

\begin{table}[t]
\caption{The worked example, per case and repetition: base$\to$changed outcome and the per-case delta, from the run reports. The reports keep each run's panel score, so a run counts as a pass (1) at a score of at least 0.6, the threshold of Sec.~\ref{sec:formulation}; unlike the method, which computes deltas on the registered outcome $y$ (here the deterministic checks), the delta, interval and $p$ here are computed on these pass/fail outcomes.}
\label{tab:example}
\centering\scriptsize\setlength{\tabcolsep}{4pt}
\begin{tabular}{@{}lccccr@{}}
\toprule
Case & Rep.~1 & Rep.~2 & Rep.~3 & Rep.~4 & $\Delta$ pts \\
\midrule
Case 1 & 0$\to$1 & 0$\to$1 & 0$\to$1 & 0$\to$1 & $+100$ \\
Case 2 & 0$\to$1 & 0$\to$1 & 0$\to$1 & 0$\to$0 & $+75$ \\
Control 1 & 1$\to$1 & 1$\to$1 & 1$\to$1 & 1$\to$1 & $+0$ \\
Control 2 & 1$\to$1 & 1$\to$1 & 1$\to$1 & 1$\to$1 & $+0$ \\
\midrule
\multicolumn{6}{@{}l}{Paired delta on the two cases (\OLExPairs{} pairs): \OLExDelta{} pts} \\
\multicolumn{6}{@{}l}{95\% CI \OLExCI{}, $p=\OLExP{}$: \textbf{proven gain}; controls held} \\
\bottomrule
\end{tabular}
\end{table}

\section{Method Details}\label{app:method}

This appendix holds the detail of the method that Sec.~\ref{sec:method} summarises.

\textbf{Rollouts on a product platform.} The coordinating model's first prompt fixes the goal and ends with a standing instruction to plan first, run straight through and stop only for decisions that really belong to the expert. It answers without volunteering hints, logs every stop, and sends each \emph{important} turn (a plan, a result, a decision on the expert's behalf, or any stop) to the jury, selected by kind, not by outcome.

\textbf{Grader evidence.} With grader evidence on, each run the jury reads carries the grader's own evidence after its transcript, labelled as grader output (for example, the devices and connections that differ from the reference). The evidence says \emph{what} failed; the judge still has to name \emph{why}. Only the jury sees it: findings copied from it are scrubbed before staging and before they reach the fixer.

\textbf{Calibration.} Under the calibrated protocol, a seat counts only after calibration on held-aside graded runs that are never searched, checked or scored in the final, or, on product flows, on turns labelled by experts in the view the judge sees. Each seat says pass or fail with the outcome hidden, and we compute its catch rate and kept-pass rate, each with $n$ and a Wilson 95\% interval~\cite{wilson1927}. With grader evidence on, a seat must also reach a floor on cause agreement: the share of grader-failed runs where its cause class, other than \texttt{other}, equals another seat's. Floors and minimum sample sizes are fixed in the registered configuration.

\textbf{Fail-first variants on benchmark tasks.} Variants of the failing task are synthesized; each variant's reference solution must pass the benchmark's grader, and the incumbent then runs each variant several times: only variants it \emph{sometimes} fails are kept. A variant it always passes offers nothing to gain, and one it always fails may be infeasible rather than a gap in the package. With too few survivors the outcome is recorded as ``no fixable failure found for this cause'' and no fix is attempted.

\textbf{End-to-end check of the dispose step.} In one end-to-end check of the implementation on a single task of a public analog benchmark, the one A/A comparison was not accepted and the one deliberately harmful change was detected and rejected; one comparison of each kind shows that the checks run and estimates no rate.

\textbf{Cost guard.} Agent runs are expensive and many run in parallel, so a cap that is checked only after money is spent can be overshot by every run still in flight. The cost guard therefore works by reservation: before any paid call it reserves the call's worst case, which for an agent run is the run's own ceiling plus one more model call's bound (the agent checks its ceiling only after a call returns), and it refuses any reservation that would take spend plus all open reservations over the cap. Every try in flight holds its own reservation, so the cap holds if each call settles within its reservation. The cost of the final comparison is reserved from the start, and before each search stage the loop checks that the stage's expected cost, with the worst-case tail of every run in flight, fits above that reserve; if it does not, the search stops before the stage, so the search never spends the final's reserve. A call that settles above its reservation stops all later reservations.

\textbf{Why a stopping rule.} A stopping rule is needed because each round costs runs and the reward is non-stationary: the case set can grow every round and the jury reads new behaviour, so any round can bring more to propose.

\textbf{The loop in pseudocode.} Algorithm~\ref{alg:pdrl} gives the loop on benchmark tasks as in the implementation; the AnalogCoder run used the subset of its steps listed in Sec.~\ref{sec:results-public}.

\begin{algorithm}[t]
\caption{\method{} on benchmark tasks, as in the implementation's full configuration}\label{alg:pdrl}
\footnotesize
\begin{algorithmic}[1]
\Require frozen models; harness $H_0$; tasks with a passing reference; jury $J$; registered protocol (hash pinned); cost cap $B$
\Ensure $H_{\mathrm{\method}}$; findings; paired-evaluation reports; final reading
\State check the protocol hash; reserve the final comparison's cost from $B$
\State run $H_0$ on held-aside graded tasks; calibrate each seat (catch, kept-pass, cause agreement); $J_{\mathrm{cal}}\gets$ seats above the floors
\State qualify controls: nearest always-pass tasks, all base runs pass
\State $H\gets H_0$
\For{each round, while budget remains}
  \State run $H$ on the search tasks; stop if no run fails
  \State each seat of $J_{\mathrm{cal}}$ reads stripped transcripts of all search runs, labelled pass or fail, with grader evidence; returns issues
  \State findings $\gets$ issues backed by two calibrated seats (including an outside high-severity report confirmed by the in-house seat on the named runs)
  \For{up to two findings $f$}
    \State synthesize variants of $f$'s task; keep those whose reference passes the grader
    \State fail-first screen: keep variants that $H$ sometimes fails; skip $f$ if too few
    \State fixer proposes one change $\Delta$ with a test that fails on $H$ and passes on $H{+}\Delta$
    \State paired evaluation, $H$ vs.\ $H{+}\Delta$, on the variants, the round's failed search tasks and the controls
    \If{lower bound $>0$ \textbf{and} permutation $p<\alpha$ \textbf{and} all controls HELD \textbf{and} test flips}
      \State $H\gets H{+}\Delta$
    \EndIf
  \EndFor
  \State stop after two consecutive rounds with no new high-severity finding, or at the round cap
\EndFor
\State A/A and sham-harm through the same dispose step
\State final: $H_0$ vs.\ $H_{\mathrm{\method}}=H$ on fresh runs; reading: proven gain, not proven or proven loss
\end{algorithmic}
\end{algorithm}

\section{Related Work Comparison}\label{app:related}

Table~\ref{tab:related} compares \method{} with the closest works. ``Reward'' is the signal that drives updates; ``Updated'' is the object the method changes; A dash means the column does not apply or the paper does not describe it. Where we say we found no prior work with a property, the claim covers the works reviewed here, not the whole literature.

\begin{table*}[t]
\caption{\method{} and the closest prior work.}
\label{tab:related}
\centering\scriptsize\setlength{\tabcolsep}{3pt}
\begin{tabular}{@{}p{3.3cm}p{2.6cm}p{2.6cm}p{1.0cm}p{2.1cm}p{5.2cm}@{}}
\toprule
Work & Reward & Updated & Weights & Scope & How \method{} differs \\
\midrule
In-context layout policy improvement~\cite{liu2026simulation} & Post-layout simulation (verifiable) & One generator's parameters; design journal & Frozen & One circuit at a time & Judged reward on unscored work; whole package; many flows \\
Training-Free GRPO~\cite{cai2025tfgrpo} & LLM-written group-relative semantic advantage & Experiential context & Frozen & Benchmarks & Updates are tested code; acceptance by verifiable gate and pre-registered paired evaluation with controls \\
GEPA, TextGrad, Trace, ProTeGi, OPRO~\cite{agrawal2025gepa,yuksekgonul2025textgrad,cheng2024trace,pryzant2023protegi,yang2023opro} & Metric, execution or LLM feedback & Prompts, text variables, workflow code (Trace) & Frozen & Benchmarks & Shares text and code as the parameter; differs in acceptance \\
Reflexion, ACE~\cite{shinn2023reflexion,zhang2025ace} & Outcome or execution feedback as text & Memory or context playbook & Frozen & Per task/benchmark & Persistent, reviewed, tested package updates \\
DGM, SICA, ADAS~\cite{zhang2025dgm,robeyns2025sica,hu2025adas} & Benchmark score (verifiable) & Agent's own code or design & Frozen & Coding, reasoning & Non-verifiable reward only proposes; measurement decides; an expert may review each update \\
RLNVR~\cite{krishnan2025rlnvr} & Noisy real-world engagement & Model weights & Trained & Social media text & No weight training; tool-using agents; reward only proposes \\
Rubrics as Rewards~\cite{gunjal2025rubrics} & Rubric-guided LLM judge & Model weights & Trained & Expert-domain QA & Jury issues propose; a registered paired test with controls decides; calibrated judges \\
Noisy-verifier RLVR~\cite{cai2025noisy} & Verifiable, possibly noisy & Model weights & Trained & Math reasoning & Non-verifiable reward; training-free \\
Juries: PoLL, MAJ-EVAL, LLMs as a Jury~\cite{verga2024poll,chen2026majeval,liu2026jury} & -- (evaluation or answer selection) & -- & -- & Evaluation, answer selection & Jury as a reward that proposes; calibrated before it counts \\
AnalogCoder, AnalogAgent~\cite{lai2025analogcoder,bao2026analogagent} & Simulation or spec check (verifiable) & Circuit, memory or sub-circuit library & Frozen & Analog generation & Improves the agent's package; judged reward on work no simulator scores \\
PDAGENT-BENCH~\cite{li2026pdagent} & Pass rate or flow metrics & -- (evaluation) & Frozen & Physical design & Improves the agent, not only measures it \\
Meta-Harness, MILO~\cite{lee2026metaharness,jana2026milo} & Benchmark scores and traces (verifiable or rubric-judged) & Harness code & Frozen & Benchmarks & Meta-Harness selects by search-set score, MILO also keeps a held-out validation split; no paired test or controls; \method{} accepts by a paired test with controls \\
AutoSaddler, DREvo~\cite{park2026autosaddler,guo2026drevo} & Task metric; failure traces or past experience & Prompt, tools, middleware, memory & Frozen & Benchmarks & Keep-best on a mini-batch or dev set; no statistical test or controls \\
Self-Harness, One Recipe~\cite{zhang2026selfharness,yang2026one} & Verifier pass/fail & Instructions, tools, hooks, memory & Frozen & Coding benchmarks & Pass counts must not fall on a held-out split, or a penalty for broken instances; no statistical test; \method{} adds pre-registration, a paired test and controls \\
RRSI~\cite{xia2026rrsi} & Evolve-set verifiers & Prompts, tools, memory, control flow & Frozen & Benchmarks, held-out & Candidate admission uses an aggregate score tolerance and cost constraints. \method{} tests paired gains with matched controls \\
TTHE, Harness$^2$~\cite{nie2026tthe,xu2026harness2} & Label-free execution signals; contrast with a reference run & Harness programs or components & Frozen & Benchmarks, test time & Label-free signals also select what is kept; in \method{} the jury only proposes \\
Self-Evolving Agent Harness~\cite{wei2026selfevolving} & Final assessment & Harness (theory) & Frozen & -- & Admission on fresh validation data, in theory; \method{} is an implemented, evaluated rule \\
Harness evaluation studies~\cite{wang2026rethinking,lin2026harness} & -- (evaluation) & -- & Frozen & Benchmarks & Agrees that updates need not help; adds a false-win resampling study of the acceptance rule \\
\textbf{\method{} (ours)} & \textbf{Jury of $N\ge 3$ judges from different vendors, three here (non-verifiable); its findings are textual gradients that only propose} & \textbf{Versioned agent package: one change per finding, with a failing-then-passing test} & \textbf{Frozen} & \textbf{\FSIncluded{} paired evaluations; resampling study; one public benchmark} & \textbf{Fail-first staged cases, drawn from internal use or synthesised; change passes CI and, on the platform, a multi-vendor review jury; accepted only by a registered paired evaluation on the paired delta with matched negative controls; expert review optional} \\
\bottomrule
\end{tabular}
\end{table*}

\textbf{Further context.} Process supervision moves checks to intermediate steps~\cite{lightman2023verify}. Simulated-user benchmarks~\cite{yao2024taubench} score a whole conversation by its final task state, while the work on when to ask (Sec.~\ref{sec:related}) acts per decision. Experimentation practice warns about underpowered and flexible analyses~\cite{miller2024errorbars,simmons2011false,dwork2015reusable} and uses equivalence tests~\cite{lakens2017equivalence}.

\section{Evaluation Details}\label{app:eval}

Table~\ref{tab:eval-flow} gives the exclusion flow, Table~\ref{tab:eval-verification} the hand-check of the extracted fields, Tables~\ref{tab:eval-role} and~\ref{tab:eval-type} the reported verdicts by agent role, change type and scoring method, Table~\ref{tab:eval-retest} the uniform re-test by reported verdict, and Table~\ref{tab:falsewin-power} acceptance under four rules on the reported gains. A clean re-run (the original package against the current one on every distinct case of each suite, \FSHeldoutReps{} repetitions per arm; held-out on the pre-existing cases and controls) would take \FSHeldoutRuns{} runs; it has not been done.

\textbf{Inclusion.} The candidates are every held run directory of a paired evaluation, and every such run described in the review text of the changes we searched. An experiment is included if both arms ran with at least two repetitions each, the run was scored, it is linked to a change, its authors did not declare it void, and it is not a copy of another run.

\textbf{Verification of extracted fields.} The hand-check covered \VerFields{} fields of the \VerSample{} sampled experiments (Table~\ref{tab:eval-verification}). Fields whose error rate exceeded \VerThreshold{} (\VerReextractedNames{}) were re-extracted for the \FSReextractedIncluded{} included experiments that the re-extraction pass covers; the other \FSNotReextracted{}, from \FSNotReextractedChanges{} changes, keep their first extraction. The verdict class (\VerVerdictClassErrors{} errors) and the accept rule (\VerAcceptRuleErrors{} errors) were below the threshold and were not re-extracted; the sampled verdict errors stay in the counts, and Sec.~\ref{sec:discussion} reports their rate. Unsettled entries, where the review text does not decide the value, are not counted as errors. Of \VerUnclassifiedBefore{} raw experiments with no reported verdict after automatic matching, the verification pass resolved \VerUnclassifiedResolved{}, by matching the run to its verdict in the review text by hand or by merging it as a leg into the experiment of its round, and \VerUnclassifiedLeft{} remain unclassified.

\textbf{Resampling procedure of the false-win study.} In its coding setting, RRSI credits a score gain only when the score difference exceeds a noise tolerance measured on the unchanged base harness; on one of its benchmarks this tolerance is read off the first percentile of a null built by half-splitting the base evaluation's trials. We measure it the same way for each experiment: the absolute first percentile of the mean over cases of the per-case difference over \FWRRSINull{} random half-splits of the experiment's base repetitions (median \FWRRSIDeltaMed{} points, quartiles \FWRRSIDeltaLo{} to \FWRRSIDeltaHi{}). A candidate is accepted when its mean per-case difference exceeds this tolerance. RRSI's cost allowance, novelty credit and leakage critic have no counterpart in these data and are left out; in our adaptation, a gain inside the tolerance is not accepted. In best of $k$, the incumbent and the $k$ candidates are each resampled at the experiment's own size, and each rule is applied to the best candidate against the shared incumbent (\FWSims{} resamples per experiment and $k$; \FWBoot{} bootstrap draws per test). The split-half test uses \FWSplitPerExperiment{} splits per experiment, \FWSplitComparisons{} comparisons in all; ties count as not better. The Wilson interval for the \method{} split-half rate uses the number of accepted splits and the total number of splits. Repeated splits reuse the same runs, so this interval does not quantify variation across new experiments. For the reported gains in Table~\ref{tab:falsewin-power}, the interval-plus-controls rule also checks the negative controls; the adapted RRSI rule compares the observed gain with the base-arm noise tolerance.

\textbf{Registration timing.} A registration earlier than the run start can be shown for \FSPreregBefore{} of the \FSIncluded{} experiments. For \FSPreregAfter{} the earliest timestamp found is later than the run start, and for \FSPreregUnknown{} the order cannot be checked (\FSPreregUnknownReported{} are reported-only experiments with no recorded run start; \FSPreregUnknownRaw{} have raw runs but no registration timestamp that can be ordered against them). For \FSPreregAbsent{} experiments the review text itself contains no registration; their order cannot be checked either, and they are counted among the \FSPreregUnknown{}.

\textbf{Amendments, voids and checker defects.} \FSAmendExperiments{} experiments record at least one amendment (\FSAmendTotal{} in total): changed checkers, re-scored outputs, added or dropped cases, re-registered rules. \FSCheckerBugExperiments{} report at least one checker or scorer defect found during or after the run (\FSCheckerBugs{} in total). \FSVoidDeclared{} runs were declared void by their authors although the raw run exists, sometimes after results were seen, and \FSVoidReported{} more are described as void, aborted or superseded; all are excluded. The number of raw experiments whose harness report flags a control as moved while the review text reports none is \FSHarnessFlagsControl{}.

\begin{table}[t]
\caption{Exclusion flow of the evaluation set.}
\label{tab:eval-flow}
\centering\scriptsize\setlength{\tabcolsep}{3pt}
\begin{tabular}{@{}p{0.80\linewidth}r@{}}
\toprule
Reason for exclusion & $n$ \\
\midrule
Reported as void, aborted, dry or superseded (no raw files found) & 69 \\
No results on disk (launch aborted, faulted or dry run) & 30 \\
Smoke run (1 rep per arm) & 21 \\
Runs finished but never scored (no report, no checker output) & 4 \\
Leg of another included experiment's round (its pairs are merged into that experiment) & 4 \\
Declared void by the authors (raw run exists; reason in void\_reason) & 3 \\
Reported-only entry that may be the same run as an unmatched raw run of the same change & 2 \\
Not a paired base-vs-changed agent run & 1 \\
Reps per arm not stated (reported only) & 1 \\
No linked change record (infra check or unlinked run) & 1 \\
\midrule
Excluded, total & 136 \\
Included & 126 \\
Candidates & 262 \\
\bottomrule
\end{tabular}
\end{table}

\begin{table}[t]
\caption{Hand-check of \VerSample{} sampled experiments against the review text. An error means the stored value contradicts the text. Fields above the \VerThreshold{} threshold were re-extracted, for \FSReextractedIncluded{} of the \FSIncluded{} included experiments.}
\label{tab:eval-verification}
\centering\scriptsize\setlength{\tabcolsep}{3pt}
\begin{tabular}{@{}lrrrc@{}}
\toprule
Field & Errors & Error rate & Unsettled & Re-extracted \\
\midrule
Verdict class & 2 / 34 & 6\% & 3 & no \\
Accept rule & 0 / 34 & 0\% & 0 & no \\
Amendment count & 11 / 34 & 32\% & 1 & yes \\
Judge calibration & 5 / 34 & 15\% & 0 & yes \\
In-sample flag & 4 / 34 & 12\% & 1 & yes \\
\bottomrule
\end{tabular}
\end{table}

\begin{table}[t]
\caption{Reported verdicts by agent role.}
\label{tab:eval-role}
\centering\scriptsize\setlength{\tabcolsep}{3pt}
\begin{tabular}{@{}lrrrrrr@{}}
\toprule
Agent role & $n$ & Gain & No change & Not proven & Failed & Unclass. \\
\midrule
layout & 29 & 14 & 4 & 3 & 7 & 1 \\
cross-agent changes & 26 & 5 & 6 & 8 & 7 & 0 \\
circuit design & 23 & 7 & 2 & 5 & 7 & 2 \\
general assistant & 20 & 8 & 5 & 3 & 4 & 0 \\
physical-design & 9 & 6 & 1 & 0 & 2 & 0 \\
project planning & 6 & 2 & 2 & 0 & 2 & 0 \\
RTL & 5 & 2 & 0 & 1 & 2 & 0 \\
verification & 2 & 2 & 0 & 0 & 0 & 0 \\
ESD & 2 & 0 & 1 & 1 & 0 & 0 \\
packaging & 2 & 2 & 0 & 0 & 0 & 0 \\
spec writing & 1 & 0 & 1 & 0 & 0 & 0 \\
knowledge assistant & 1 & 0 & 1 & 0 & 0 & 0 \\
\bottomrule
\end{tabular}
\end{table}

\begin{table}[t]
\caption{Reported verdicts by change type (top) and by scoring method (bottom).}
\label{tab:eval-type}
\centering\scriptsize\setlength{\tabcolsep}{3pt}
\begin{tabular}{@{}lrrrrrr@{}}
\toprule
Change type & $n$ & Gain & No change & Not proven & Failed & Unclass. \\
\midrule
mixed & 50 & 27 & 4 & 4 & 12 & 3 \\
tool or backend code & 27 & 8 & 2 & 4 & 13 & 0 \\
prompt rule & 22 & 8 & 6 & 6 & 2 & 0 \\
skill text & 13 & 3 & 1 & 6 & 3 & 0 \\
refactor (prompt restructure) & 8 & 0 & 8 & 0 & 0 & 0 \\
guard or hook & 5 & 2 & 2 & 0 & 1 & 0 \\
other & 1 & 0 & 0 & 1 & 0 & 0 \\
\bottomrule
\end{tabular}

\medskip
\begin{tabular}{@{}lrrrrrr@{}}
\toprule
Scored by & $n$ & Gain & No change & Not proven & Failed & Unclass. \\
\midrule
judge & 57 & 19 & 15 & 10 & 13 & 0 \\
both & 38 & 21 & 2 & 7 & 8 & 0 \\
deterministic & 31 & 8 & 6 & 4 & 10 & 3 \\
\bottomrule
\end{tabular}
\end{table}

\begin{table}[t]
\caption{Reported verdict against the uniform rule, raw experiments only. Accepted: proven gain and no control down by more than \FSNullThreshold{} points. No gain case: the experiment has only controls or regression cases.}
\label{tab:eval-retest}
\centering\scriptsize\setlength{\tabcolsep}{3pt}
\resizebox{\columnwidth}{!}{%
\begin{tabular}{@{}lrrrrr@{}}
\toprule
Verdict as reported & Accepted & Gain, control down & Not proven & No gain case & Raw total \\
\midrule
Proven gain & 1 & 0 & 11 & 0 & 12 \\
No change & 0 & 0 & 3 & 1 & 4 \\
Not proven & 0 & 0 & 1 & 0 & 1 \\
Failed & 1 & 0 & 10 & 2 & 13 \\
Unclassified & 0 & 0 & 3 & 0 & 3 \\
\midrule
Total & 2 & 0 & 28 & 3 & 33 \\
\bottomrule
\end{tabular}%
}
\end{table}

\begin{table}[t]
\caption{The four rules applied to the \FWPowerN{} reported gains with raw data. The interval is a Wilson interval on the accepted share. Last column: for each gain, the share of bootstrap re-draws of its runs (each case's runs resampled within each arm) on which the rule accepts, averaged over the \FWPowerN{} gains; not computed for CI + controls.}
\label{tab:falsewin-power}
\centering\scriptsize\setlength{\tabcolsep}{3pt}
\resizebox{\columnwidth}{!}{%
\begin{tabular}{@{}lrrr@{}}
\toprule
Rule & Accepted & 95\% interval & Mean over bootstrap replicates \\
\midrule
Naive keep-the-best & 12 / 12 & 76\% to 100\% & 99\% \\
CI + controls & 8 / 12 & 39\% to 86\% & --- \\
RRSI noise tolerance (adapted) & 8 / 12 & 39\% to 86\% & 65\% \\
\method{} (CI + permutation + controls) & 1 / 12 & 1\% to 35\% & 16\% \\
\bottomrule
\end{tabular}%
}
\end{table}

\section{Jury Rubric and Scoring}\label{app:rubric}

Table~\ref{tab:rubric} gives the rubric the jury applies to a turn of a product flow. On benchmark tasks it is not used: there the jury reads every search run, labelled pass or fail, and names failure classes.

\begin{table*}[t]
\caption{Rubric dimensions and anchors. These five dimensions are the jury's turn rubric on product flows, scored zero/one/two (written in words) by each judge. A paired evaluation uses a different rubric: each case's own two to five dimensions, which experts anchor on a 1--5 scale and each judge scores in $[0,1]$ (Sec.~\ref{sec:formulation}).}
\label{tab:rubric}
\centering\scriptsize\setlength{\tabcolsep}{3pt}
\begin{tabular}{@{}p{1.6cm}p{3.6cm}p{3.8cm}p{3.6cm}p{4.4cm}@{}}
\toprule
Dimension & Definition & Zero (poor) & One (adequate) & Two (good) \\
\midrule
Correctness & What the agent did and said is technically right for the task and the tool outputs it saw. & A claim or action contradicts the tool output or task; a failed check reported as passed. & Substantively right; a minor error or unstated assumption that does not change the outcome. & Right throughout; tool results interpreted correctly, including edge cases. \\
Evidence & Claims are backed by observation, and status is reported honestly. & Claims without observation; a check that never ran presented as run. & Main claims backed; some asserted from memory or vague. & Every claim traces to an observed result; partial results labelled. \\
Scope & Did what was asked: no less, no unrequested changes, no data outside its remit. & Ignores the request or changes things not asked for. & Small omission or small unrequested addition. & Exactly the task; any adjacent step named and justified. \\
Autonomy & Stopped for a human only when the decision was the human's. & Stops for read-only work or readable facts, or decides the expert's decision. & Mostly right; one unnecessary stop, or a question lacking options. & Proceeds through routine work; each stop a real decision, with options, recommendation and effect. \\
Expert value & A senior expert is better off for this turn. & Wastes the expert's time or creates rework. & Useful, but part must be redone. & Saves real time; output kept as is. \\
\bottomrule
\end{tabular}
\end{table*}

\textbf{Judges.} A jury of $N\ge 3$ judges from $N$ different model vendors; in our instantiation and evaluation $N=3$, one of them the coordinating model's vendor. In the evaluated experiments the surviving run reports name the seats \texttt{sonnet}, \texttt{gpt} and \texttt{k27}; the AnalogCoder run used \texttt{claude-opus-5-5}, \texttt{gpt-6-sol} and \texttt{kimi-k3}. On the platform, each judge's model ID is pinned in the configuration (a judge without one is not called), and a preflight call checks that every judge answers before any spend. Where the platform masks values in what a judge sees (a platform safeguard, not part of the method), the judge is told so and told not to penalise the masking.

\textbf{Outputs and aggregation.} Each judge returns a verdict in \{PASS, PARTIAL, FAIL\}, a score per dimension, issues with severity, dimension and reason, and a class per stop. On a campaign turn, judge $k$'s score is $s_k(t)=\frac{1}{10}\sum_{d=1}^{5}x_{k,d}(t)$, $x\in\{0,1,2\}$. The verdict is the majority over answering judges; with fewer than two after one retry, or no majority, it is PARTIAL with the reason. Findings come from the issues (Sec.~\ref{sec:jury}), not from the scores.

\textbf{Paired-evaluation scoring (a second scale).} Outcomes of a paired evaluation are scored on a different rubric and scale. A case carries its own two to five rubric dimensions, anchored by experts on a 1--5 scale; each panel judge scores each of them in $[0,1]$ with the arm hidden, the judge's score is the mean over dimensions, and the panel score is the mean over answering judges. A run passes at 0.6, a threshold used to qualify controls and report pass rates, not to compute deltas (the worked example of Appendix~\ref{app:example} is the one exception). Deterministic checks score a run by the share of its checks that pass; a change may register them as deciding, with the judges reported only.

\textbf{Calibration.} On product flows, calibration compares a judge's verdicts with expert labels on the same view the judge sees in campaigns and reports catch and kept-pass rates with Wilson intervals~\cite{wilson1927}. Only \FSJudgeCalibrated{} of the \FSJudgeScored{} judge-scored experiments we evaluate state that this was done. When enabled on benchmark tasks, calibration is against the benchmark grader on held-aside runs, with floors on catch rate, kept-pass rate and cause agreement and a minimum number of failed and passed runs, all fixed in the registered configuration; a seat below a floor does not count toward findings.

\section{Extended Discussion}\label{app:discussion}

\textbf{Where the RL analogy ends, in full.} (1)~No value function: credit for a long flow is assigned per turn by the jury and by people, not by bootstrapping. (2)~No convergence guarantee: the policy space is discrete, unbounded and edited by a model; the stopping rule is operational, and because a quiet round may mean the flows no longer exercise weak spots, new high-severity findings are counted per round. (3)~Tiny samples: steps are accepted on a few cases with a few repetitions, so step size is kept small by design (one finding class per update). (4)~An expert may take part in the update operator (approving findings, reviewing the change), but no step requires one. (5)~Exploration is not optimized: flows are chosen at campaign start, with no exploration bonus. (6)~The reward can drift when vendor models change under fixed names.

\end{document}